\documentclass{article}
\usepackage{graphicx, hyperref, amsfonts, amsmath, amssymb, amsthm, xcolor, tikz, tikz-cd}
\usepackage[main, preprint]{neurips_2026}
\usepackage{booktabs}
\usepackage{cleveref}

\definecolor{niceblue}{rgb}{0,0.08,0.45}

\hypersetup{
    colorlinks=true,
    linkcolor=niceblue,
    citecolor=niceblue,
    urlcolor=niceblue
}

\newtheorem{theorem}{Theorem}
\newtheorem{lemma}{Lemma}
\newtheorem{proposition}{Proposition}
\newtheorem{corollary}[theorem]{Corollary}
\newtheorem{definition}{Definition}

\newtheorem{remark}{Remark}
\newtheorem{example}{Example}
\newtheorem*{nontheorem}{Theorem}
\newtheorem*{nonlemma}{Lemma}
\newtheorem*{nonproposition}{Proposition}

\newcommand{\R}{\mathbb R}
\newcommand{\N}{\mathbb N}
\newcommand{\E}{\mathbb E}
\newcommand{\Z}{\mathbb Z}
\newcommand{\ind}[1]{\mathbf{1}\!\left[#1\right]}
\DeclareMathOperator{\SC}{\sf SC}
\DeclareMathOperator{\DISJ}{\sf DISJ}

\DeclareMathOperator{\poly}{\rm poly}
\DeclareMathOperator{\psize}{\sf psize}
\DeclareMathOperator{\gsize}{\sf gsize}
\DeclareMathOperator{\supp}{\sf supp}
\DeclareMathOperator{\orb}{\sf orb}
\DeclareMathOperator{\Fix}{\sf Fix}
\newcommand{\WL}{\textrm{1-WL}}

\newcommand{\tol}{\tau}
\newcommand{\Sm}{S_n}

\usepackage{algorithm}
\usepackage{algpseudocode}
\usepackage{mathtools}

\title{The Cost of Symmetry: Universality and Hardness for Permutation-Invariant Neural Networks}

\author{
  Dashiell Bhattacharyya \\
  Harvard University\\
  Cambridge, MA 02138 \\
  \texttt{dbhattacharyya@college.harvard.edu} \\
}

\begin{document}
\maketitle

\begin{abstract}
    Permutation-invariant machine learning architectures, such as DeepSets, Set Transformers, Graph Neural Networks, and $k$-GNNs, are each highly used and studied individually. We unify them into a single complexity-theoretic framework: noisy symmetric circuits. Each architecture falls into our hierarchy at a level $k$, parameterized by the order of interactions it captures. Within this framework, we characterize the representational parameter overhead of imposing symmetry. At level $1$, where DeepSets operate, every symmetric function on boolean input computable by a neural network has an equivalent stacked DeepSet, at the cost of an additive blowup nearly linear in the input size; for an explicit function the resulting size is optimal up to polylogarithmic factors. This same function strictly separates level $1$ from level $2$ in parameter count. At level $2$, where Set Transformers and GNNs operate, an additive blowup nearly linear in the input size suffices for WL-invariant functions. These results show that symmetric compilation is \textit{low-cost} for the invariant targets covered by our theorems. Synthetic experiments illustrate the framework.
\end{abstract}

\section{Introduction}
\label{sec:intro}

Many applications of machine learning are naturally invariant under permutations of their input: such problems appear in the analysis of molecules, point-clouds, and graphs. Architectures built to respect permutation-invariance, such as DeepSets \cite{zaheer2018deepsets}, Set Transformers \cite{lee2019settransformerframeworkattentionbased}, and Janossy pooling networks \cite{murphy_janossy_2019} for sets, Graph Neural Networks \cite{4700287} and their higher-order variants \cite{morris2021weisfeilerlemanneuralhigherorder} for graphs, have proved incredibly successful at tasks where their asymmetric variants fail to perform well \cite{zaheer2018deepsets, 
gilmer2017neural, xu2019powerfulgraphneuralnetworks}. We place all of these architectures in a unified complexity hierarchy, and use this hierarchy to answer the question \textit{how much does imposing permutation-invariance on our model cost in parameters}? We give the formal specifications of the architectures considered here in Appendix~\ref{app:architecture-specs}, and show how they embed in our framework in \Cref{prop:architectures}.

\paragraph{Framework.}

Each of the architectures we study maintains exclusively symmetric state. More formally, the $\Sm$-action on their inputs extends naturally to an action on every neuron, gate, or internal value. By a theorem of Anderson and Dawar \cite{anderson2014symmetriccircuitsfixedpointlogics}, any such architecture admits a labeling: every gate of the computation can be associated with a \textit{support} $S \subseteq [n]$: every permutation of $[n]$ fixing $S$ pointwise maps the gate to itself, so its value is unchanged by any such permutation. The support size of every neuron in a DeepSet is at most one, GNNs and Set Transformers use support size at most two, and higher-order architectures such as $k$-GNNs and Janossy pooling networks have likewise bounded support size. Our main technical tool is the notion of $\SC_k^\tau$, a class of noisy symmetric circuits with support size $k$ and noise $\tau$, a natural extension of Anderson and Dawar's symmetric circuit model to real-valued Lipschitz gates and finite precision arithmetic bounded by $\tau$. All commonly used permutation-invariant architectures fall naturally into this paradigm, and we can use the shared properties of these architectures to analyze them rigorously. 

\paragraph{Main Contributions.}

We bound the parameter cost of symmetry, measured as additive parameter overhead, in terms of the size of the input. For graph input, we let $n$ be the number of vertices, $d_2$ the dimension of the edge labels, and $d_1$ the dimension of the vertex labels. We can consider functions on sets to be functions on graphs of no edges. Once the parameter budget $P$ is at least $\tilde O(n^2d_2 + nd_1)$, the famous Weisfeiler--Leman (WL) graph isomorphism test, which bounds support size $2$ architectures (\Cref{lem:wl-barrier}), is the only obstruction we find: every WL-invariant function computed by an asymmetric neural network with $C$ parameters is computed by a support-$2$ symmetric circuit with $C + \tilde O(n^2d_2+nd_1)$ parameters. At support $1$ the corresponding overhead is tight in the sense of \Cref{rem:result1-tight}; at support $2$ it is an upper bound.

Below the threshold, symmetric architectures are additionally bound by communication complexity. A noisy sum gate with tolerance $\tau$ conveys only $O(\log(1/\tau))$ bits of information, which is $O(\log n)$ for inverse-polynomial $\tau$. For $\SC_1^\tau$, we use this to construct an explicit parameter lower bound of $\tilde \Omega(nd_1)$ via two-party communication complexity. This both separates $\SC_1^\tau$ from $\SC_2^\tau$ in this regime, and gives explicit functions with lower bounds analogous to the latent-dimension bounds of \cite{wagstaff2019limitationsrepresentingfunctionssets, wagstaff_universal_2021}. While this parameter regime is not completely natural for classical neural networks since they are not often of sublinear size, this regime is natural for symmetric architectures, whose parameter counts typically do not grow with $n$. These bounds show a fundamental hardness limiting $\Sm$-invariant architectures, not found above the $P$ threshold.

Explicitly, we will show the following results:
\begin{enumerate}
    \item \textbf{Unified framework.} We define $\SC_k^\tol$ (\Cref{sec:prelims}) and show it captures DeepSets ($k{=}1$), Set Transformers ($k{=}2$), GNNs ($k{=}2$), $k$-GNNs ($k{+}1$), and Janossy pooling.
    \item \textbf{Universality at $k{=}1$.} For symmetric functions on sets of $n$ boolean vectors of length $d_1$, every neural network is computable in $\SC_1^\tol$ with $\tilde O(nd_1)$ additive parameter overhead (\Cref{thm:result1}).
    \item \textbf{Universality at $k{=}2$ modulo WL.} For WL-invariant properties of graphs on $n$ vertices, every neural network is computable in $\SC_2^\tol$ with $\tilde O(n^2d_2 + nd_1)$ additive parameter overhead, and the new circuit matches the original in worst-case error (\Cref{thm:result2}, Corollary~\ref{cor:lossless}).
    \item \textbf{Learning-theoretic transfer.} PAC and SQ guarantees for NNs transfer to $\SC_2^\tol$ compilations without loss of sample complexity; the parameter overhead from symmetry is $\tilde O(n^2 d_2 + nd_1)$ (\Cref{thm:result4}).
    \item \textbf{Fundamental hardness below threshold.} When below the parameter threshold, known work in communication complexity gives provably hard functions for DeepSets (\Cref{thm:result5}). This yields a fundamental separation between DeepSets and Set Transformers and provides an explicit function with lower bounds analogous to those of \cite{wagstaff2019limitationsrepresentingfunctionssets}, using our framework.
\end{enumerate}

\section{Related Work}
\label{sec:related}

\paragraph{Symmetric circuits and logic.} Anderson \& Dawar 
\cite{anderson2014symmetriccircuitsfixedpointlogics} formalize symmetric 
circuits and the support theorem over finite domains, the direct 
predecessor to our $\SC_k^\tau$ class. Dawar \& Wilsenach establish 
unconditional lower bounds in this model, separating symmetric circuit 
classes for permanent versus determinant 
\cite{dawar_et_al:LIPIcs.ICALP.2020.36, dawar2024lowerboundssymmetriccircuits}. 
Atserias, Bulatov \& Dawar \cite{AffineSystems} and Grohe 
\cite{Grohe2010} connect fixed-point logics with counting to the WL 
hierarchy, providing logical characterizations that we use implicitly 
through the WL-invariance of $\SC_k^\tau$.

\paragraph{Weisfeiler--Leman and graph neural networks.} Weisfeiler \& 
Leman \cite{Leman2018THERO} introduced the color-refinement procedure, 
with Cai, F\"urer \& Immerman \cite{Cai1992} establishing the $k$-WL 
hierarchy and its equivalence to $(k{+}1)$-variable counting logic. Xu 
et al. \cite{xu2019powerfulgraphneuralnetworks} align the Graph 
Isomorphism Network with 1-WL, formalizing WL as a representational 
ceiling for message-passing GNNs; Morris et al. 
\cite{morris2021weisfeilerlemanneuralhigherorder} extend this 
correspondence to higher-order GNNs and $k$-WL. M\"uller \& Morris 
\cite{muller_aligning_2024} establish analogous WL-alignment for graph 
transformer architectures. Shirzad et al. 
\cite{shirzad_exphormer_2023} pursue sparse transformer architectures 
for graphs with strong empirical performance.

\paragraph{Expressivity of $\Sm$-invariant architectures.} Maron et al. 
\cite{maron2019invariantequivariantgraphnetworks} and Segol \& Lipman 
\cite{segol2020universalequivariantsetnetworks} characterize 
invariant and equivariant universality for graph and set networks 
respectively, but do not give parameter bounds. Wagstaff et al. \cite{wagstaff2019limitationsrepresentingfunctionssets, wagstaff_universal_2021} establish a latent-dimension bottleneck for continuous DeepSet representations. Sanford, Hsu \& Telgarsky 
\cite{sanford_representational_nodate} use communication-complexity 
techniques (triple-detection) to separate transformers from recurrent 
and feedforward architectures, in a similar spirit to our 
$\SC_1^\tau$-vs-$\SC_2^\tau$ separation in \Cref{thm:result5}.

\paragraph{Communication complexity.} Our \Cref{thm:result5} reduces to 
the deterministic two-party set-disjointness lower bound 
\cite{KalyanasundaramSchnitger}, which gives $\Omega(N)$ bits of communication required to compute set disjointness on sets of size $N$, 
even in the randomized setting.

\section{Preliminaries and Framework}
\label{sec:prelims}

\subsection{Input setup}
\label{sec:prelims-input}

We define our input in full generality, such that sets, graphs, and hypergraphs are all instantiations of the same object.

\begin{definition}[Labeled Hypergraph Input]
\label{def:input}
    We define our input as a labeled hypergraph on $n$ vertices. For each $i$, we call $R$ a function of \textbf{arity} $i$ if $R : [n]^i \to \R$. Our input is therefore inputs $d_1, d_2, \dots \in \N$ and a collection of relations $R_{ij}$ where $j \in [d_i]$ and $R_{ij}$ denotes the $j$th function of arity $i$.
\end{definition}

\begin{example}
    We may represent a weighted graph with $d_1 = 0, d_2 = 1$, and $d_i = 0$ for $i > 2$. Our only input is the edge function $E : [n]^2 \to \R$, a function of arity two. 
\end{example}

\begin{example}
    We may represent a set of $n$ vectors in $\R^d$ by $d_1 = d$, $d_i = 0$ for $i > 1$. Our functions $\{R_i\}_{i=1}^d$ where $R_i : [n] \to \R$ give the $i$th entry of each vector. 
\end{example}

Throughout the paper, our universality results (\Cref{thm:result1,thm:result2,thm:result4}) are stated for boolean inputs, i.e., $R_{ij} : [n]^i \to \{0, 1\}$. For real input we apply them to $f \circ Q_b$, where $Q_b$ rounds each coordinate to a fixed $b$-bit format and each $b$-bit coordinate is encoded by $b$ boolean coordinates; this multiplies each $d_i$ by $b$, a constant factor for fixed $b$ (e.g.\ $b = 32$). The error against $f$ itself is $\sup_x |f(x) - f(Q_b(x))|$, at most $L_f \Delta_b$ for an $L_f$-Lipschitz $f$ (\Cref{rem:propagated-error}).

\subsection{Symmetric Circuits}
\label{sec:prelims-circuits-informal}
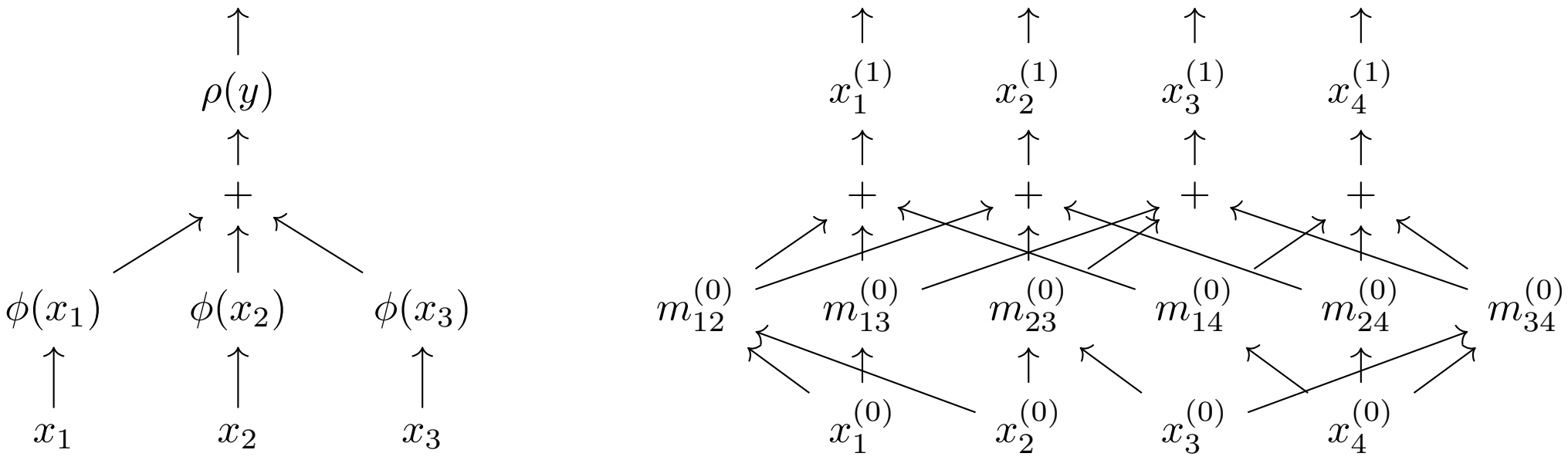
\begin{figure}[H]
    \centering
\[\begin{tikzcd}[sep=small]
	& {} &&&&& {} & {} & {} & {} & \\
	& {\rho(y)} &&&&& {x_1^{(1)}} & {x_2^{(1)}} & {x_3^{(1)}} & {x_4^{(1)}} \\
	& {+} &&&&& {+} & {+} & {+} & {+} \\
	{\phi(x_1)} & {\phi(x_2)} & {\phi(x_3)} &&& {m_{12}^{(0)}} & {m_{13}^{(0)}} & {m_{23}^{(0)}} & {m_{14}^{(0)}} & {m_{24}^{(0)}} & {m_{34}^{(0)}} \\
	{x_1} & {x_2} & {x_3} &&&& {x_1^{(0)}} & {x_2^{(0)}} & {x_3^{(0)}} & {x_4^{(0)}}
	\arrow[from=2-2, to=1-2]
	\arrow[from=2-7, to=1-7]
	\arrow[from=2-8, to=1-8]
	\arrow[from=2-9, to=1-9]
	\arrow[from=2-10, to=1-10]
	\arrow[from=3-2, to=2-2]
	\arrow[from=3-7, to=2-7]
	\arrow[from=3-8, to=2-8]
	\arrow[from=3-9, to=2-9]
	\arrow[from=3-10, to=2-10]
	\arrow[from=4-1, to=3-2]
	\arrow[from=4-2, to=3-2]
	\arrow[from=4-3, to=3-2]
	\arrow[from=4-6, to=3-7]
	\arrow[from=4-6, to=3-8]
	\arrow[from=4-7, to=3-7]
	\arrow[from=4-7, to=3-9]
	\arrow[from=4-8, to=3-8]
	\arrow[from=4-8, to=3-9]
	\arrow[from=4-9, to=3-7]
	\arrow[from=4-9, to=3-10]
	\arrow[from=4-10, to=3-8]
	\arrow[from=4-10, to=3-10]
	\arrow[from=4-11, to=3-9]
	\arrow[from=4-11, to=3-10]
	\arrow[from=5-1, to=4-1]
	\arrow[from=5-2, to=4-2]
	\arrow[from=5-3, to=4-3]
	\arrow[from=5-7, to=4-6]
	\arrow[from=5-7, to=4-7]
	\arrow[from=5-8, to=4-6]
	\arrow[from=5-8, to=4-8]
	\arrow[from=5-9, to=4-8]
	\arrow[from=5-9, to=4-11]
	\arrow[from=5-10, to=4-9]
	\arrow[from=5-10, to=4-10]
	\arrow[from=5-10, to=4-11]
\end{tikzcd}\]
    \caption{Visualization of a DeepSet layer (left) computing $\rho\left(\sum_{i=1}^n \phi(x_i)\right)$ and a simplified message passing GNN layer (right) computing messages $m_{ij} = f(x_i^{(0)}, x_j^{(0)})$ and $x_i^{(1)} = \sum_{k} m_{ik}$. Both are represented as circuits similar to \Cref{def:circuit}. }
    \label{fig:circuit-example}
\end{figure}

We consider both DeepSets and Graph Neural Networks. Consider a single layer of a simplified version of both, displayed in Figure~\ref{fig:circuit-example}.

See that these circuits are visually invariant under the action of $\Sm$: permuting the $x_i$ by some $\sigma \in S_n$ likewise induces a permutation sending $\phi(x_i) \mapsto \phi(x_{\sigma(i)})$, $m_{ij} \mapsto m_{\sigma(i)\sigma(j)}$, and so on and so forth. The symmetry action on the input extends to a symmetry action on the circuit. This property is how the architecture enforces symmetry; at every point in its computation, a symmetric architecture maintains \textbf{symmetric state}. We note additionally the following two properties of the induced circuit of all architectures we consider.

\begin{enumerate}
    \item[(a)] All aggregations are linear: DeepSet layers, message aggregations, and all architectures we will consider aggregate information via summation.
    \item[(b)] Aggregations are accurate only up to floating point error: if a DeepSet has $\phi(x_1) \gg \phi(x_i)$ for $i \neq 1$, it is likely that the DeepSet will not be able to depend on the other inputs.
\end{enumerate}
We formalize both these observations into the following definition of noisy symmetric circuits.

\subsection{Symmetric Circuits, Formally}
\label{sec:prelims-circuits-formal}

\begin{definition}[Noisy Neural Circuit]
\label{def:circuit}
Let $\mathcal G$ be a finite set of functions $g_1, \dots, g_r$ where $g_i : \R^{d_i} \to \R$ Lipschitz on $[-B, B]^{d_i}$ for some $B$. We define a noisy neural circuit on $\mathcal G$ with noise $\tau \in \R_{\geq 0}$ to be a directed acyclic graph with the following types of vertices:
\begin{itemize}
    \item \textbf{Input Gates}: Each input gate has some index $i$, arity $k$, and is labeled with some $S \in [n]^k$. Evaluating this gate corresponds to computing $R_i(S_1, \dots, S_k)$.
    \item \textbf{Constant Gates}: Each constant gate is associated some $c \in \R$.
    \item \textbf{Computation Gates}: Each computation gate is associated some $g \in \mathcal G$, has in-degree $d_i$ with its inputs ordered, and computes $g$ on its $d_i$ inputs, when its inputs are within $[-B, B]^{d_i}$.
    \item \textbf{Noisy Sum Gates}: Each noisy sum gate has arbitrary in-degree $r$, and computes for inputs $c_1, \dots, c_r$ with $\|c_i\|_\infty \leq 1$,
    \[
    \frac1r \sum_{i=1}^r c_i + \eta,
    \]
    where $\eta$ is some adversarial noise satisfying $|\eta| \leq \tau$.
\end{itemize}
For a circuit $C$ we let $G(C)$ be its gate set, the set of vertices in this graph. We additionally designate one gate $g \in G(C)$ as the output gate ${\rm out}(C) = g$. A \emph{noise realization} assigns to every noisy sum gate an error $\eta$ with $|\eta|\le\tau$. We say $C$ \emph{computes} $f$ on a domain $D$ if for every $X \in D$ and every noise realization the output equals $f(X)$ (and respectively computes $f$ within error $\varepsilon$ if the output is always within $\varepsilon$ of $f(X)$).

\end{definition}

\begin{definition}[Symmetry Condition]
\label{def:symmetry}
We say a noisy neural circuit is a noisy \textbf{symmetric} circuit if it is endowed with a group action permuting the gates $\rho : \Sm \times G(C) \to G(C)$, satisfying the following conditions: for $\sigma \in \Sm$,
\begin{itemize}
    \item An input gate computing $R_i(S_1, \dots, S_k)$ for $S_j \in [n]$ gets mapped to an input gate computing $R_i(\sigma(S_1), \dots, \sigma(S_k))$.
    \item A constant gate associated to some $c$ gets mapped to a constant gate associated to the same $c$.
    \item A computation gate associated to some $g$ gets mapped to a computation gate associated to the same $g$.
    \item A noisy sum gate gets mapped to another noisy sum gate.
    \item If $(u, v)$ is an edge in $C$, then $(\rho(\sigma, u), \rho(\sigma, v))$ is an edge in $C$, entering the same input position when $v$ is a computation gate.
    \item The output gate is mapped to itself: $\rho(\sigma, {\rm out}(C)) = {\rm out}(C)$.
\end{itemize}
See that this enforces (1) that every value in the circuit's internal state is equivariant under a natural action of $\Sm$, and (2) that the final value outputted by the circuit is $\Sm$-invariant.
\end{definition}

\subsection{Support and $\SC_k^\tau$}
\label{sec:prelims-support}

\begin{definition}[Support \cite{anderson2014symmetriccircuitsfixedpointlogics}]
\label{def:support}
    A set $S\subseteq[n]$ is a \emph{support} of a gate $g$ if every permutation fixing $S$ pointwise fixes $g$. We write $\supp(g)$ for its unique minimum-size support in the bounded-support regime used here; we outline this more formally in \Cref{rem:support-convention}.
\end{definition}

Informally, in Figure~\ref{fig:circuit-example}, this associates to the message $m_{ij}$ in a GNN the support set $\{i, j\}$, while it associates to the vertex features $x_i^{(0)}$ the support set $\{i\}$. Values with support $\emptyset$ are permutation-invariant.

\begin{definition}[$\SC_k^\tol$]
\label{def:sc-class}
    We define $\SC_k^\tau$ to be the class of functions $f : X \to \R$ computable by families of polynomial-size noisy symmetric circuits satisfying the following properties:
    \begin{itemize}
        \item Every gate has a support of size at most $k$.
        \item The noise tolerance of the sum gates is $\tau$.
        \item The Lipschitz activation set $\mathcal G$ includes ReLU, sigmoid, tanh, addition, and multiplication.
    \end{itemize}
\end{definition}

We take $\tau$ to be inverse-polynomial in $n$, with the precise bound stated in each theorem.

\begin{remark}[Noiseless Regime]
    If we take $\tau = 0$, we end up in the realm of abstract infinite-precision models. Given boolean input, such a model can encode its entire input multiset into one real number in a single aggregation; \Cref{rem:noiseless-encoding} gives a construction using addition, multiplication, and constants. Therefore, $\tau > 0$ is both realistic and needed to exclude such physically unrealizable encodings.
\end{remark}

\subsection{Size Metrics}
\label{sec:prelims-size}

\begin{definition}[Gate Orbit]
\label{def:gate-orbit}
For the gate action $\rho$ of a symmetric circuit $C$, the orbit of $g \in G(C)$ is $\orb(g) := \{\rho(\sigma, g) : \sigma \in \Sm\}$. Gates in one orbit are copies of the same operation under permutations of the input indices.
\end{definition}

For a symmetric circuit, gates of support size $k$ have an orbit of size $\Theta(n^k)$. However, as a neural architecture, the number of parameters for such a gate is $1$, not $n^k$. Therefore, to quantify the complexity of a noisy symmetric circuit, we need a new notion of circuit size.

\begin{definition}[Parameter Size and Gate Size]
\label{def:size}
    Let $\gsize(C)$, the gate size, be the number of gates in a circuit $C$. We let $\psize(C)$, the parameter size, be the number of $\Sm$-orbit representatives in $G(C)$. 
\end{definition}
As seen above, $\gsize(C) \leq n^k\psize(C)$. Notably, parameter size is a notion of the model's complexity, while gate-size is a notion of the model's test-time runtime. When referring to a model's size, we will by default mean the parameter size, as this is the more natural quantity.

\subsection{Additive Universality}
\label{sec:prelims-additive}

We are interested in comparing sizes of symmetric architectures to classical asymmetric ones.

\begin{definition}[Neural Network]
\label{def:nn}
A \emph{neural network} is a noisy neural circuit over $\mathcal G$ (\Cref{def:circuit}) with no noisy sum gates, equipped with the trivial group action; all of its gates are exact. Its \emph{size} is its number of gates, including input and constant gates, which equals its parameter size under the trivial action. A network $h$ computes $f$ on $D$ if $h(X) = f(X)$ for every $X \in D$.
\end{definition}
Our compilations replicate a neural network gate for gate at support $\emptyset$, so they impose no assumptions on the source network.

To compare model sizes across these two objects, we define the following notion.

\begin{definition}[Additive Universality]
\label{def:additive}
    Let $U$ be a class of functions, and $\mathcal A, \mathcal B$ two classes of circuits. We say, for input size $N$, that $\mathcal A$ is $g(N)$-additively universal for $\mathcal B$ on function family $U$ if, for every $b \in \mathcal B$ of size $C$ computing some $f \in U$, there is some $a \in \mathcal A$ of size $\leq g(N) + C$ computing $f$ in the sense of \Cref{def:circuit}. We say this is \textbf{low-cost} if $g(N) = \tilde O(N)$, and \textbf{uniform} if a deterministic algorithm, given the source circuit and input dimensions, outputs a description of the compiled circuit in time polynomial in the source and output description lengths.  
\end{definition}

\begin{remark}[Approximate Computation]
\label{rem:approximate-universality}
We call a family $\mathcal A$ $g(N)$-additively universal for $\mathcal B$ up to error $\varepsilon$ if $|b(X)-a(X)| \leq \varepsilon$ for all $X, b \in \mathcal B, a \in \mathcal A$ and all possible realizations of noise. The discrete extraction stages of \Cref{thm:result1,thm:result2} are exact under their stated noise budgets. For real input, quantization error and numerical error are accounted for separately; see \Cref{rem:propagated-error}.
\end{remark}

\subsection{Architectures as Symmetric Circuits}
\label{sec:prelims-architectures}

\begin{proposition}[Architectures Embed in $\SC_k^\tol$]
\label{prop:architectures}
    Suppose the architectures of Appendix~\ref{app:architecture-specs} aggregate sums with error at most $\tol$, subject to Appendix~\ref{app:architectures}. Then DeepSets $\subseteq \SC_1^\tol$ on arity-1 input; GNNs $\subseteq \SC_2^\tol$ on arity-2 input; $k$-GNNs $\subseteq \SC_{k+1}^\tol$; Janossy pooling with window $w$ is contained in $\SC_w^\tol$. Set Transformers $\subseteq \SC_2^\tol$ on arity-1 input when additionally $\tol < e^{-2M}/2$, where $M$ bounds the attention scores.
\end{proposition}

\begin{proof}[Proof sketch]
    We treat each architecture individually.
    \begin{enumerate}
        \item DeepSets compute $\rho \left( \sum_{i=1}^n \phi (x_i) \right)$, where the values $\phi(x_i)$ live at support $\{i\}$, the sum is a noisy sum gate up to floating point error, and $\rho$ lives at support $\emptyset$.
        \item GNNs compute messages $m_{ij}$ which live at support $\{i, j\}$ in terms of their support $\{i\}$ and support $\{j\}$ vertex values. They aggregate $\sum_{j} m_{ij}$ up to floating point error at support $\{i\}$. Post-processing of these messages remains at support $\{i\}$, then repeating this procedure preserves the max support size.
        \item Set Transformers take a little more work due to softmax normalization. They aggregate pairwise (support $\{i, j\}$) quantities to update the individual embeddings (which live at support $\{i\}$), but we defer the formal treatment of this relationship to Appendix~\ref{app:architectures}, as they require the stronger condition $\tol < \exp(-2M)/2$ stated above.
        \item Higher-order GNNs store values for each $k$-tuple of vertices, which live at support $\{i_1, \dots, i_k\}$. Message passing relates two of these which share most of their support, and as such messages live at support size $k + 1$.
        \item Janossy pooling with window $w$ consists of a sum gate over the ${n \choose w}$ possible supports of size $w$. Therefore, these have support size at most $w$.
    \end{enumerate}
    For all architectures, more formal treatment of this correspondence can be found in Appendix~\ref{app:architectures}.
\end{proof}

Graph transformers with positional or structural encodings fall under \Cref{prop:architectures} only when the encoding is equivariant; we address this formally in \Cref{rem:graph-encodings}.

\subsection{Weisfeiler--Leman}
\label{sec:prelims-wl}

We use the joint color refinement version of the Weisfeiler--Leman (WL) graph isomorphism test (\Cref{def:wl}), which tracks both edge directions and agrees with the standard 1-WL test on undirected input. We write $G \sim_\WL G'$ for WL-equivalence, and call a function WL-invariant if it is constant on WL-equivalence classes. The following lemma bounds the expressivity of support-$2$ circuits; we prove it in Appendix~\ref{app:wl-barrier}.

\begin{lemma}[WL barrier]
\label{lem:wl-barrier}
Let $C$ be a noisy symmetric circuit on input of arity at most $2$, with support size at most $2$ and computation gates of arity at most $a$. Suppose $n > \max(4, a+3)$. If $C$ computes $f$, then $f(G) = f(G')$ whenever $G \sim_\WL G'$. If $C$ computes $f$ within error $\varepsilon$, then $|f(G) - f(G')| \le 2\varepsilon$ for such $G,G'$.
\end{lemma}

Since $\mathcal G$ is finite, every function in $\SC_2^\tol$ is WL-invariant for sufficiently large $n$. This extends the known WL barrier for message-passing architectures \cite{xu2019powerfulgraphneuralnetworks, morris2021weisfeilerlemanneuralhigherorder} to our circuit model.

\section{Main Results}
\label{sec:main}

\subsection{Universality at $k=1$}
 \label{sec:result1}

\begin{theorem}[Multiset Extraction]
\label{thm:result1}
Let $U_1$ be the class of symmetric functions on arity-1 boolean input. $\SC_1^\tol$ is uniformly $\tilde O(nd_1)$-additively universal for neural networks on $U_1$, when $\tau < 1/(2n)$. 
\end{theorem}

That is, for every neural network of size $C$ (\Cref{def:nn}) computing $f \in U_1$, there is a symmetric circuit of parameter size $C + \tilde O(nd_1)$ computing $f$ exactly under $\tol < 1/(2n)$. 

\begin{proof}[Proof sketch]
    We construct an $\tilde O(nd_1)$-sized $\SC_1^\tol$ circuit to extract its input in a fixed order. We may then run our asymmetric neural network on the extracted input, for a total size of $C + \tilde O(nd_1)$.

    The idea of the $\tilde O(nd_1)$-sized circuit is as follows. We progressively build up a sorted multiset of our input, $S$. At each round, we binary-search bit-by-bit on the $2^{d_1}$ possible values to find the lexicographically largest uncounted input $x$, then add $x$ with its multiplicity to $S$ (\Cref{alg:multiset-extraction}). Finally, we unfold $S$ into the sorted input array, using one further aggregation per output bit (\Cref{lem:unfold}). This is an $\tilde O(nd_1)$-sized $\SC_1^\tau$ symmetric circuit. We include the full proof in Appendix~\ref{app:result1}.
\end{proof}

\begin{remark}[Tightness]
\label{rem:result1-tight}
\Cref{thm:result5} gives an explicit $f_*$ requiring $\Omega(nd_1/\log n)$ parameters in $\SC_1^\tol$. Since $f_*$ has a neural network of size $\tilde O(nd_1)$ (\Cref{prop:fstar-asym}), our compilation is optimal among $\SC_1^\tol$ circuits up to polylogarithmic factors. The extraction stage is likewise optimal (\Cref{rem:canon-tight}). A matching additive separation from neural networks remains open: a network reading all $nd_1$ bits already has $nd_1$ input gates, so compilation increases its size by at most a polylogarithmic factor.
\end{remark}

\subsection{Universality at $k=2$ up to WL}
\label{sec:result2}

\begin{theorem}[WL Extraction]
\label{thm:result2}
Let $U_2$ be the class of WL-invariant symmetric functions on arity-2 boolean input. Then $\SC_2^\tol$ is uniformly $\tilde O(n^2d_2 + nd_1)$-additively universal for neural networks on $U_2$, when $\tau < 1/(2n^2)$. 
 \end{theorem}

That is, for every neural network of size $C$ computing $f \in U_2$, there is a symmetric circuit of parameter size $C + \tilde O(n^2d_2 + nd_1)$ computing $f$ exactly under $\tol < 1/(2n^2)$.

\begin{proof}[Proof sketch]

We construct a $\tilde O(n^2d_2 + nd_1)$-sized $\SC_2^\tau$ circuit that, on input $G$, constructs a graph $\tilde G$ such that $\tilde G \sim_{\rm WL} G$. If some WL-invariant $f$ has an asymmetric neural network $h$, by WL-invariance $f(G) = f(\tilde G) = h(\tilde G)$, so the composition of our circuit with $h$ yields a $C_h + \tilde O(n^2d_2 + nd_1)$-sized $\SC_2^\tau$ circuit that computes $f$.

The idea of the circuit is as follows.
\begin{itemize}
    \item Label each vertex and edge label by its index in the lexicographically descending list of distinct labels returned by \Cref{alg:multiset-extraction,alg:multiset-2}. This index depends only on the label multiset, not on vertex order. Include self-loops in this multiset. (\Cref{alg:canon}).
    \item Run WL refinement on the transformed graph, as originally shown to be possible by \cite{xu2019powerfulgraphneuralnetworks, morris2021weisfeilerlemanneuralhigherorder}.
    \item Extract the multiset induced by the WL refinement procedure into the support-$\varnothing$ state of the circuit.
    \item Given this WL profile, construct at support $\emptyset$ a graph $\tilde G$ on $n$ internal \emph{slots}, which are not identified with input vertices, agreeing with $G$ in WL class.
    \item Recover the original bitstring labels of $\tilde G$ by aggregating over the input.
\end{itemize}
We formally describe and analyze the circuit in Appendix~\ref{app:result2}, but we outline the key lemma below. 
\end{proof}

\begin{lemma}[Indistinguishability of Input and Reconstruction]
\label{lem:wl-preservation}
Let $G$ be an arity-2 input. Let $\tilde G$ be the reconstruction produced by our algorithm \Cref{alg:recon}. Then $G \sim_{\WL} \tilde G$. That is, $G$ and $\tilde G$ produce the same WL multiset, and therefore are isomorphic up to the WL graph isomorphism test.
\end{lemma}

We additionally prove the slight strengthening of \Cref{thm:result2}: if the neural network only approximates $f$, our reduction maintains the worst-case error. 

\begin{remark}
    Any neural network $h$ that depends on every input coordinate has at least $n^2 d_2 + nd_1$ input gates, so for such $h$ we may instead think of \Cref{thm:result2} as computing $f$ in $\tilde O(C_h)$ parameters.
\end{remark}

\begin{corollary}[Lossless compilation]
\label{cor:lossless}
Let $f^* : \mathcal{G}_n \to \R$ be WL-invariant and let $h : \mathcal{G}_n \to \R$ be any neural network on boolean graph input. Let $h'$ be its $\SC_2^\tol$ compilation. Then $h'(G) = h(\mathrm{Recon}(G))$, where $\mathrm{Recon}(G) \sim_\WL G$, and hence
\[
    |h'(G) - f^*(G)| \leq \sup_{G' \sim_\WL G} |h(G') - f^*(G')|.
\]
In particular, compilation does not increase the worst-case approximation error against $f^*$.
\end{corollary}

\begin{remark}[Tightness of the Compilation]
\label{rem:tightness}
The $\tilde O(n^2 d_2 + nd_1)$ compilation overhead is nearly linear in the input size. Unlike the support-$1$ result, we do not have a matching lower bound on the $\SC_2^\tol$ cost of a specific WL-invariant graph function. The support-$1$ communication reduction does not directly yield such a bound at support size $2$, and particular targets may require much less overhead. At either support size, it remains open to find an explicit invariant function whose symmetric parameter cost exceeds its neural network size by an additive term nearly linear in the input size (\Cref{rem:result1-tight}).
\end{remark}

\begin{remark}[Combinatorial barrier at $k = 3$]
\label{rem:conway}
The natural extension of the reconstruction in \Cref{thm:result2} to $\SC_3^\tol$ would 
require reconstructing a $2$-WL-equivalent graph from its $2$-WL profile. 
A uniform construction would have to produce an efficient method to determine the existence of a strongly regular graph with parameters 
$\mathrm{srg}(99, 14, 1, 2)$ (Conway's 99-graph), whose existence has 
been open since 1969 \cite{conway99}. Thus, we believe that \Cref{thm:result2}'s 
reconstruction-based strategy does not uniformly extend to $k \ge 3$; 
see \Cref{app:result3}.
\end{remark}

\subsection{Learning-Theoretic Implications}
\label{sec:result4}

\begin{theorem}[Learning-Theoretic Transfer]
\label{thm:result4}
Let $f^* \in U_2$ be a 1-WL-invariant target and $\mathcal{H}$ a class 
of neural networks on arity-2 graph input. For each of the learning 
models below, any learner $\mathcal{A}$ for $(\mathcal{H}, f^*)$ induces 
a learner $\mathcal{A}'$ for $f^*$ outputting hypotheses in $\SC_2^\tol$, 
with identical query/sample complexity and additive hypothesis parameter 
overhead $\tilde O(n^2 d_2 + nd_1)$:
\begin{enumerate}
    \item \emph{PAC learning} (realizable \cite{valiant1984}): 
        $\mathcal{A}'$ inherits $\mathcal{A}$'s sample complexity and 
        error bound when $\mathcal A$ is distribution-free.
    \item \emph{Agnostic PAC} (improper, \cite{Kearns1994}): 
        when $\mathcal{A}$ is distribution-free, $\mathcal{A}'$ compares 
        against the transformed class $\{h \circ \mathrm{Recon} 
        : h \in \mathcal{H}\}$.
    \item \emph{SQ} (\cite{kearns1993}): $\mathcal{A}'$ uses the same 
        query complexity and tolerance.
\end{enumerate}
Such learners exist in the symmetric case if they exist in the asymmetric case.

\end{theorem}

The proof in \Cref{app:result4} uses the fixed map $\mathrm{Recon}$, independent of the data, and the identity $\mathrm{compile}(h) = h \circ \mathrm{Recon}$.

\Cref{thm:result4} establishes an \emph{upper bound}: any NN learner's guarantees transfer to $\SC_2^\tol$ compilations. We now record the complementary \emph{lower bound}: $\SC_2^\tol$ architectures cannot be trained to distinguish WL-equivalent inputs, regardless of the learning procedure.

\begin{proposition}[SGD preserves WL-invariance]
\label{prop:sgd-wl-invariant}
Let $f_\theta$ be an $\SC_2^\tol$ architecture evaluated with exact aggregation ($\eta \equiv 0$), with $n$ sufficiently large. Let $\mathcal{D} = \{(x_i, y_i)\}_{i=1}^m$ and $\mathcal{D}' = \{(x'_i, y_i)\}_{i=1}^m$, where $x_i \sim_\WL x'_i$ for every $i$. For any loss $L$, batch schedule, learning rate, and initialization $\theta_0$, SGD on $\mathcal{D}$ and $\mathcal{D}'$ produces identical parameter trajectories $\{\theta_t\}_{t \ge 0}$.

Thus, gradient-based training is insensitive to WL-preserving changes to the training data.
\end{proposition}

The corresponding statement for $\SC_{k+1}^\tol$ and $k$-WL would require a support-$(k+1)$ version of \Cref{lem:wl-barrier}, which we leave open.

\begin{remark}
     \Cref{prop:sgd-wl-invariant} extends to any standard first-order optimizer including SGD, momentum, Adam, AdaGrad, and AdamW \cite{sutskever2013importance, adam, adamw, adagrad}.
\end{remark}

Once the additive overhead is affordable, \Cref{thm:result4,prop:sgd-wl-invariant} identify WL as the only representational obstruction to symmetric learning at $k\le2$. With exact aggregation, WL-preserving changes to the data leave training and prediction unchanged. Below this regime, symmetric architectures face additional hardness when the parameter budget is smaller than the input size. Continuity-based latent-dimension lower bounds for DeepSets \cite{wagstaff2019limitationsrepresentingfunctionssets} motivate the corresponding question for boolean input. We give explicit noise-dependent parameter lower bounds and separate $\SC_1$ from $\SC_2$ in this regime.

\subsection{Hardness Below the Threshold}
\label{sec:result5}

\begin{theorem}[Parameter Separation]
    \label{thm:result5}
    Let $c \ge 3$ be a constant, $n$ even, $d_1 \ge 2\lceil \log_2 n \rceil + 4$, and $n^{-c} \le \tol < 1/(2n^2)$. There exists an explicit $\Sm$-invariant function $f_* : \{0, 1\}^{n \times d_1} \to \{0, 1\}$ such that every $\SC_1^\tau$ circuit computing $f_*$ requires $\Omega(nd_1 / \log n)$ parameters. However, $f_*$ has an $O(d_1)$-parameter $\SC_2^\tau$ circuit. 
\end{theorem}

\begin{corollary}
    For $f_*$, the circuit obtained from \Cref{thm:result1} applied to an $\tilde O(nd_1)$-size neural network (\Cref{prop:fstar-asym}) is optimal among $\SC_1^\tol$ circuits up to polylogarithmic factors.
\end{corollary}

Via the same techniques, we get an explicit lower bound on a more natural function.

\begin{theorem}[Collision Detection]
    \label{thm:collision}
    Under the same assumptions on $n$ and $\tol$, and for $d_1 \ge \lceil \log_2 n\rceil + 2$, the \textit{collision-detection function},
    \[
    f_2(X) = \ind{\exists i \neq j : x_i = x_j},
    \]
    requires a $\SC_1^\tau$ circuit of $\Omega(n / \log n)$ parameters. However, $f_2$ has an $O(d_1)$-parameter $\SC_2^\tau$ circuit.
\end{theorem}

Both theorems assume $d_1 > \log_2 n$, as stated: when $2^{d_1} \le n$, counting the multiplicity of each of the $2^{d_1}$ possible inputs becomes the natural algorithm. This provides a natural and explicit construction analogous to the hardness proved by Wagstaff et al. \cite{wagstaff2019limitationsrepresentingfunctionssets}. 

We prove these results via a reduction to two-party communication complexity.

\begin{lemma}[$\SC_1^\tol$ and Communication]
\label{lem:sc1-simulation}
Let $C$ be an $\SC_1^\tol$ circuit with $\psize$ $P$ and $\tol \le 1/2$, and fix a partition $[n] = A \sqcup B$. Then $C$ can be simulated by a
deterministic $2$-party protocol where Alice holds $\{x_i : i \in A\}$,
Bob holds $\{x_i : i \in B\}$, and the total communication is
$O(P \log(1/\tol))$ bits.
\end{lemma}

\section{Experiments}
\label{sec:experiments}

\begin{figure}
    \centering
    \includegraphics[width=0.3\linewidth]{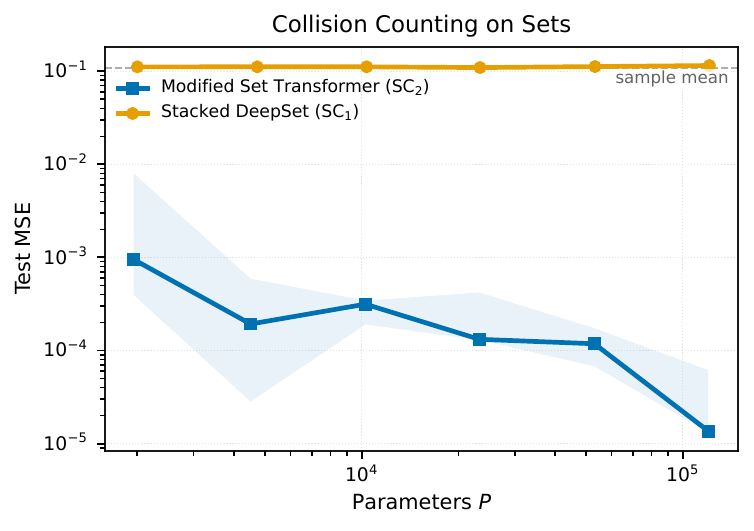}
    \caption{Validation MSE for collision counting $\log(1+\#\{i<j : x_i = x_j\})$, using a Stacked DeepSet ($\SC_1$) and the modified Set Transformer ($\SC_2$). }
    \label{fig:separation}
\end{figure}

The following experiments illustrate the framework on synthetic data. As seen in \Cref{fig:separation}, at no parameter count does the $\SC_1$ Stacked DeepSet ever beat guessing the sample mean, while at every parameter threshold a slightly modified $\SC_2$ Set Transformer achieves near-perfect collision counting. The gap persists at large parameter counts, suggesting an additional optimization difficulty.

\begin{figure}
    \centering
    \includegraphics[width=0.3\linewidth]{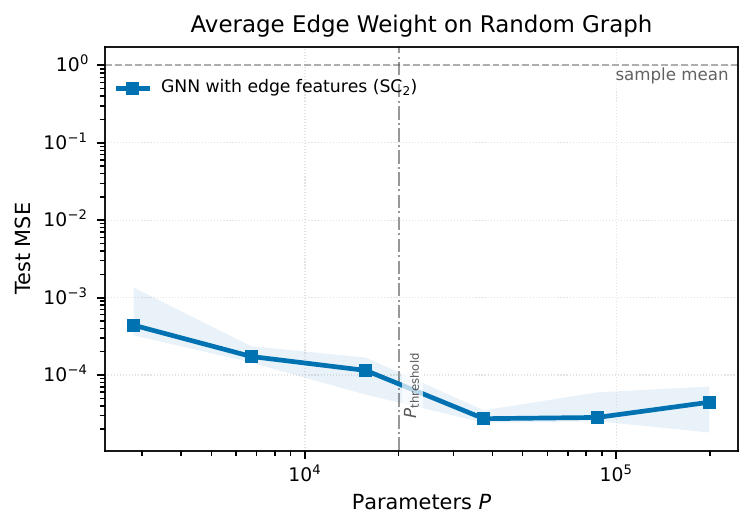}
    \includegraphics[width=0.3\linewidth]{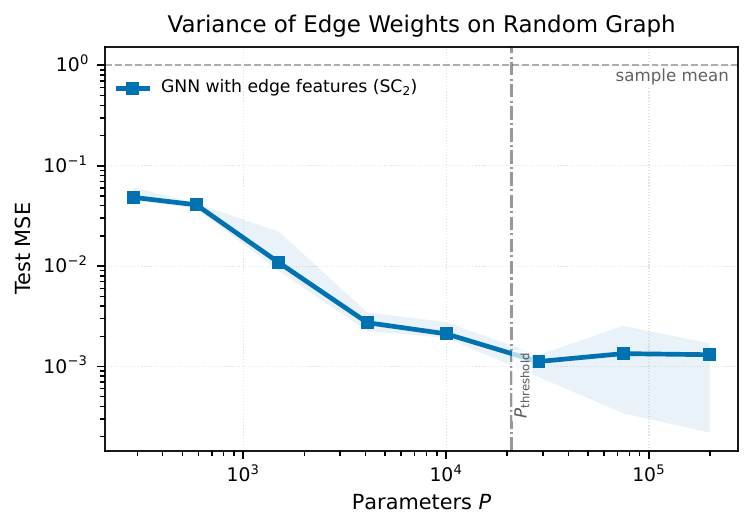}
    \includegraphics[width=0.3\linewidth]{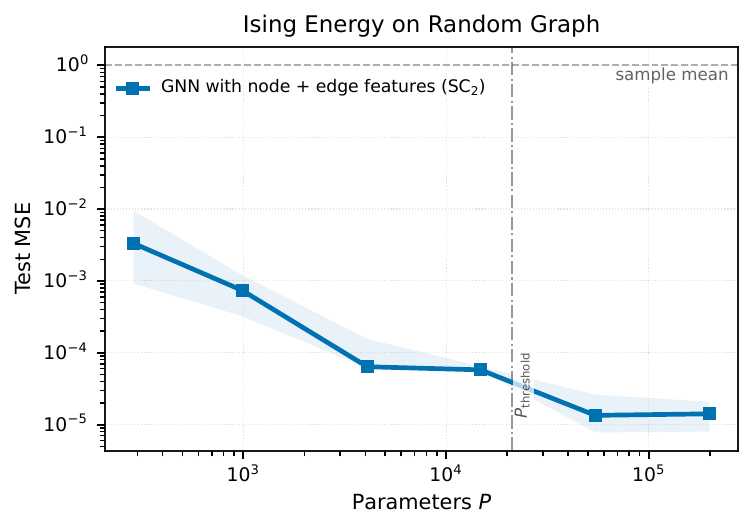}
    \caption{Visualization of the Test MSE for a GNN on three classic WL-invariant tasks. Dotted line marks the $\tilde O(n^2d_2+nd_1)$ budget of \Cref{thm:result2}, with explicit constants (no compilation is performed).}
    \label{fig:inclusion}
\end{figure}

The second experiment illustrates the framework of \Cref{thm:result2} on classic WL-invariant graph targets. We train Graph Neural Networks on labeled graphs, with target functions for the average edge weight, variance in edge weights, and Ising energy 
\(
f(G, \sigma) = \textstyle\sum\nolimits_{(u, v) \in E(G)} w_{uv} \sigma(u)\sigma(v),
\)
for $\sigma : V(G) \to \{0, 1\}$, for a slightly more realistic application of a GNN. \Cref{fig:inclusion} shows validation MSE as the parameter budget increases, with reference parameter budgets marked.

\section{Discussion}
\label{sec:discussion}

In the more natural regime of parameters, where our model can be moderately larger than the size of our input, we have shown that up to Weisfeiler--Leman, imposing invariance incurs only nearly input-linear additive parameter-orbit overhead for the targets covered by our theorems. In prior literature, many of the existing lower bounds on symmetric architectures are either in the small-model regime \cite{wagstaff2019limitationsrepresentingfunctionssets}, or come from explicit WL-indistinguishable pairs \cite{xu2019powerfulgraphneuralnetworks, Cai1992}. This is naturally explained by \Cref{thm:result2}; any strong lower bound of another form would translate into an equivalent nontrivial bound on the representational capabilities of classical neural networks (\Cref{rem:compactness}), which have proved notoriously difficult to find.

For example, compiling a GNN on $n = 100$-vertex graphs by \Cref{thm:result2} incurs an overhead of order $n^2 = 10^4$ parameters, up to the constant and polylogarithmic factors hidden in $\tilde O$, typically much smaller than the total size of the model. The WL barrier still applies, but otherwise the additional parameter cost is fundamentally small. 

For arity-$1$ data, our results therefore support using permutation-invariant architectures when the model can accommodate the $\tilde O(nd_1)$ overhead and the required precision, though it is open how the training dynamics change. For arity-$2$ data, the corresponding statement applies to WL-invariant targets, with overhead $\tilde O(n^2d_2+nd_1)$.

\subsection{Open Problems}

\paragraph{Bounding $\SC_2^\tau$.} We have bounded the class $\SC_1^\tau$ via a reduction to communication complexity. This should bound $\SC_2^\tau$ in a similar manner, but no such reduction yet has been found. We leave the task of finding lower bounds for $\SC_2^\tau$ open, and conjecture that a similar separation between $\SC_2^\tau$ and $\SC_3^\tau$ is achievable via multi-party communication complexity or more general techniques.

\paragraph{Open problems for $k \ge 3$.}
The natural reconstruction-based strategy used in \Cref{thm:result2} cannot extend to $\SC_k$ when $k \geq 3$ without resolving open problems in combinatorics. However, whether low-cost universality persists without graph reconstruction in the higher-order GNN regime is open.

\paragraph{Beyond $\Sm$.} The symmetric circuit framework extends to arbitrary $G$-actions on the input, not just $\Sm$. Notably, convolutional architectures admit representations as $(\Z/n)^2$-invariant symmetric circuits. However, support does not generalize to this regime. We leave open whether this connection can be exploited for low-cost universality analysis.

\section{Acknowledgments}

We would like to thank Leslie Valiant for helpful discussions. We would also like to thank the Harvard Undergraduate Society for AI (HUSAI) for funding the compute. We declare no competing interests.

\bibliography{references}

\newpage
\appendix

\section{Formal Specifications of the Architectures}
\label{app:architecture-specs}

We specify the variants of the architectures used in \Cref{prop:architectures}. All maps below are finite-depth neural networks with Lipschitz activations on the bounded domain under consideration, with parameters shared across input indices. The intermediate values satisfy the bounds assumed in the proposition. As in \Cref{prop:architectures}, computation gates are exact and each normalized aggregation has additive error at most $\tol$; see Appendix~\ref{app:architectures}. We write normalized sums; replacing these by unnormalized sums and absorbing the known normalization into the adjacent maps gives the same architecture for fixed $n$.

\paragraph{DeepSets.}
For arity-1 input $x_1,\ldots,x_n$, a DeepSet \cite{zaheer2018deepsets} computes
\[
    f(X)=\rho\!\left(\frac1n\sum_{i=1}^n\phi(x_i)\right).
\]
The stacked variant \cite{stackedDeepset} maintains one state $h_i^{(t)}$ for each input index, with
\[
    h_i^{(0)}=\phi_0(x_i),\qquad
    h_i^{(t+1)}=\phi_{t+1}\!\left(h_i^{(t)},\frac1n\sum_{j=1}^nh_j^{(t)}\right),\qquad
    f(X)=\rho\!\left(\frac1n\sum_{i=1}^nh_i^{(L)}\right).
\]
The same map $\phi_{t+1}$ is used at every index in layer $t$.

\paragraph{GNNs.}
For vertex labels $x_i$ and edge labels $e_{ij}$, a message-passing GNN \cite{4700287,gilmer2017neural} has initial states $h_i^{(0)}=\phi_0(x_i)$ and layers
\[
    m_{ij}^{(t)}=M_t(h_i^{(t)},h_j^{(t)},e_{ij}),\qquad
    h_i^{(t+1)}=U_t\!\left(h_i^{(t)},\frac1n\sum_{j=1}^nm_{ij}^{(t)}\right).
\]
Adjacency masking may be included in $M_t$, so this also describes aggregation over neighbors. The invariant readout is $f(X)=\rho(\frac1n\sum_i h_i^{(L)})$.

\paragraph{Set Transformers.}
For states $h_1,\ldots,h_n$, a self-attention head \cite{lee2019settransformerframeworkattentionbased} computes
\[
\begin{aligned}
    Q_i&=W_Qh_i,& K_i&=W_Kh_i,& V_i&=W_Vh_i,\\
    \alpha_{ij}&=\frac{\exp(Q_i\cdot K_j)}{\sum_{\ell=1}^n\exp(Q_i\cdot K_\ell)},&&
    o_i=\sum_{j=1}^n\alpha_{ij}V_j.
\end{aligned}
\]
Fixed score scaling is absorbed into $W_Q,W_K$. A multi-head block concatenates the head outputs at each index, applies a shared output map, and uses residual connections, normalization, and a shared MLP at that index. Normalization is assumed Lipschitz on the reachable domain, for example with a fixed positive denominator regularizer. Stacking these blocks gives states $h_i^{(L)}$, followed by invariant pooling and a readout map. For sum pooling, the output is $\rho(\frac1n\sum_i h_i^{(L)})$. Attention pooling with a fixed number of learned queries uses the same formula, with $Q_i$ replaced by a learned query for each pooling head; these queries are parameters independent of the input indices. We impose the score and value bounds of \Cref{prop:architectures}; the shifted-exponential implementation and its precision requirement are proved in Appendix~\ref{app:architectures}.

\paragraph{$k$-GNNs.}
The tuple-message-passing variant \cite{morris2021weisfeilerlemanneuralhigherorder} maintains a state $h_{\mathbf v}^{(t)}$ for every ordered tuple $\mathbf v\in[n]^k$. Its initial state is a shared map of the vertex labels, edge labels, and equality pattern on the tuple. Write $\mathbf v[a\leftarrow u]$ for replacement of coordinate $a$ by $u$, and let $e_{\mathbf v,a,u}$ comprise the labels on the union of the tuple entries and $u$. The layers are
\[
\begin{aligned}
    m_{\mathbf v,a,u}^{(t)}&=M_{t,a}(h_{\mathbf v}^{(t)},h_{\mathbf v[a\leftarrow u]}^{(t)},e_{\mathbf v,a,u}),\\
    h_{\mathbf v}^{(t+1)}&=U_t\!\left(h_{\mathbf v}^{(t)},\left(\frac1n\sum_{u=1}^nm_{\mathbf v,a,u}^{(t)}\right)_{a=1}^k\right).
\end{aligned}
\]
Maps may depend on the coordinate $a$, but not on the vertex indices. The invariant readout is $\rho(n^{-k}\sum_{\mathbf v\in[n]^k}h_{\mathbf v}^{(L)})$.

\paragraph{Janossy Pooling.}
For a window size $1\leq w\leq n$ and $S=\{i_1,\ldots,i_w\}$, define the order-averaged map \cite{murphy_janossy_2019}
\[
    \psi_w(X_S)=\frac1{w!}\sum_{\pi\in S_w}\phi_w(x_{i_{\pi(1)}},\ldots,x_{i_{\pi(w)}}).
\]
This value is independent of the enumeration of $S$. Window-$w$ Janossy pooling computes
\[
    f(X)=\rho\!\left(\binom nw^{-1}\sum_{\substack{S\subseteq[n]\\|S|=w}}\psi_w(X_S)\right).
\]
The order average is evaluated inside the shared map on each window, and the outer pooling averages over all windows. These formulas describe deterministic pooling over all subsets and orderings.

\begin{remark}[Structural and Positional Encodings]
\label{rem:graph-encodings}
An equivariant vertex or edge encoding can be treated as an additional input labeling, and \Cref{thm:result2} applies to the resulting labeled graph for targets that are WL-invariant on that input. If the encoding itself admits an $\SC_2^\tol$ implementation, it can be composed with the model, with its parameter cost counted separately. Encodings carrying information beyond the original graph's WL class may change the expressivity barrier relative to that original input.

Laplacian eigenvectors have sign ambiguity, and repeated eigenvalues introduce basis ambiguity. Such encodings fall into the equivariant-labeling case only when these choices are handled so that the resulting encoding is equivariant. Fixed index encodings, or fixed random labels not permuted with the vertices, do not satisfy the input symmetry assumptions. Random labels permuted with the vertices give an equivariant labeled input, but introduce randomness and additional information. Random node initialization can increase expressivity beyond the deterministic WL barrier \cite{abboud2021surprisingpowergraphneural}; this differs from our deterministic compiler on the original graph.

\end{remark}

\section{Proof of Proposition \ref{prop:architectures}}
\label{app:architectures}

\paragraph{Formal statement.} Our model treats computation gates as exact and introduces error only at aggregations. Hardware also rounds the outputs of computation gates; \Cref{rem:propagated-error} bounds the resulting discrepancy when the downstream sensitivities are known.

\begin{nonproposition}[\Cref{prop:architectures}, formal]
Fix $\tol > 0$. Evaluate each architecture of Appendix~\ref{app:architecture-specs} with exact computation gates and additive error at most $\tol$ in each normalized aggregation $\frac1r\sum_i c_i$. Assume
\begin{enumerate}
    \item[(A1)] all intermediate values lie in a fixed bounded set on which the architecture's maps are Lipschitz; and
    \item[(A2)] each aggregation's inputs are rescaled by a fixed constant into $[-1,1]$, with the inverse rescaling absorbed into the next map and $\tol$ measured after rescaling.
\end{enumerate}
Then the architecture is a noisy symmetric circuit with noise $\tol$ and the support bound of \Cref{prop:architectures}. For Set Transformers, assume also $|Q_i\cdot K_j| \le M$ and $\tol < e^{-2M}/2$. For example, $M = B^2d$ suffices when $\|Q_i\|_\infty,\|K_j\|_\infty \le B$ and the head dimension is $d$.
\end{nonproposition}

\begin{proof}[Proof of \Cref{prop:architectures}]
\emph{DeepSets.} A DeepSet computes $\rho\bigl(\sum_i \phi(x_i)\bigr)$ 
where $\phi, \rho$ are finite-depth networks of Lipschitz activations. 
Placing one copy of $\phi$ at each support $\{i\}$, the aggregation 
$\frac{1}{n}\sum_i \phi(x_i)$ is a noisy sum gate at support $\emptyset$; 
placing $\rho$ at support $\emptyset$ constructs the circuit. This extends naturally to the stacked variant \cite{stackedDeepset}.

\emph{GNNs.} A message-passing layer computes $m_{ij} = M(x_i, x_j, 
e_{ij})$ at support $\{i, j\}$, aggregates 
$\frac{1}{n}\sum_j m_{ij}$ at support $\{i\}$ via a noisy sum gate, and computes $h_i = U(x_i, \mathrm{agg}_i)$ at support $\{i\}$. Stacking $L$ layers preserves support $\le 2$. The final readout reduces to support 
$\emptyset$ via one more aggregation, and arbitrary neural post-processing at support $\emptyset$.

\emph{Set Transformers.} Let $x_1, \ldots, x_n$ be the bounded inputs of an attention block, at supports $\{1\}, \ldots, \{n\}$. At support $\{i\}$ compute $Q_i = W_Qx_i$, $K_i = W_Kx_i$, and $V_i = W_Vx_i$. Choose a constant $B_V > 0$ bounding $\max_j\|V_j\|_\infty$, and rescale to $\hat V_j = V_j/B_V \in [-1,1]^d$ as in (A2). Both $M$ and $B_V$ have support $\emptyset$.

At support $\{i,j\}$, compute $\xi_{ij} := \exp(Q_i\cdot K_j-M) \in [e^{-2M},1]$. This shift respects the aggregation input bound and cancels in the softmax ratio. At support $\{i\}$, use noisy sum gates to compute
\[
    S_i := \frac1n\sum_{j=1}^n \xi_{ij}+\eta_i,
    \qquad
    T_i := \frac1n\sum_{j=1}^n \xi_{ij}\hat V_j+\eta'_i,
    \qquad
    |\eta_i|,\ \|\eta'_i\|_\infty \le \tol.
\]
All summands lie in $[-1,1]$ coordinatewise. Write $S_i^0,T_i^0$ for the noiseless values. Since $S_i^0 \ge e^{-2M}$ and $\tol < e^{-2M}/2$, we have $S_i \in [e^{-2M}/2,1+\tol]$ and $T_i \in [-(1+\tol),1+\tol]^d$. Division is Lipschitz on this domain, so we may compute $O_i := B_VT_i/S_i$ at support $\{i\}$. With no noise,
\[
    B_V\frac{T_i^0}{S_i^0}
    = \frac{\sum_j\exp(Q_i\cdot K_j)V_j}{\sum_j\exp(Q_i\cdot K_j)}
    = \sum_j\alpha_{ij}V_j
    = O_i^{\mathrm{std}}.
\]
Since $T_i^0/S_i^0$ is a convex combination of the $\hat V_j$, its sup norm is at most $1$. Thus
\[
    \|O_i-O_i^{\mathrm{std}}\|_\infty
    \le B_V\frac{\|\eta'_i\|_\infty+|\eta_i|}{S_i}
    \le 4B_Ve^{2M}\tol.
\]
The noisy circuit therefore implements exactly the stated model of aggregation error for attention.

Residual connections, layer-norm, and MLP blocks act at support $\{i\}$; 
multi-head attention concatenates support-$\{i\}$ outputs; stacked 
layers preserve max support size $2$. The final readout aggregates 
support-$\{i\}$ embeddings into support $\emptyset$ via one more noisy 
sum, followed by support-$\emptyset$ post-processing.

\begin{remark}[Architecture-dependent noise tolerance]
\label{rem:transformer-tau}
The constant $M = B^2 d$ depends on the architecture's weight norms and 
head dimension, not on $n$. The reduction therefore requires 
$\tol < \exp(-2M)/2$, which is a tighter constraint than the inverse-polynomial $\tol$ used elsewhere in the paper when $M$ is large. 
A fixed floating-point format meets this condition only when its aggregation error is smaller than $\exp(-2M)/2$ for the stated norm bounds and head dimension. Reading $B$ from the trained weights determines the required tolerance, but does not guarantee that a fixed format satisfies it. We note that this stricter requirement matches actual hardware implementation; softmax is often executed in higher precision than the rest of the circuit. The two aggregations contribute at most $4B_Ve^{2M}\tol$ error to the attention output.
\end{remark}
\emph{$k$-GNNs.} We write $\mathbf v[a\leftarrow u]$ for replacement of coordinate $a$ of the $k$-tuple $\mathbf v$ by $u$. The tuple-message-passing variant has recurrence
\[
\begin{aligned}
    m_{\mathbf v,a,u}^{(t)} &= M_{t,a}(h_{\mathbf v}^{(t)},h_{\mathbf v[a\leftarrow u]}^{(t)},e_{\mathbf v,a,u}),\\
    h_{\mathbf v}^{(t+1)} &= U_t\!\left(h_{\mathbf v}^{(t)},\left(\frac1n\sum_u m_{\mathbf v,a,u}^{(t)}\right)_{a=1}^k\right).
\end{aligned}
\]
Here $e_{\mathbf v,a,u}$ comprises labels on $S(\mathbf v)\cup\{u\}$, where $S(\mathbf v)$ is the set of tuple entries. Messages have support size at most $k+1$, and aggregation returns to support $S(\mathbf v)$.

\emph{Janossy pooling.} For $S=\{i_1,\ldots,i_w\}$, let
\[
    \psi_w(X_S)=\frac1{w!}\sum_{\pi\in S_w}\phi_w(x_{i_{\pi(1)}},\ldots,x_{i_{\pi(w)}}).
\]
Window-$w$ pooling computes $\rho(\binom nw^{-1}\sum_{|S|=w}\psi_w(X_S))$. Each $\psi_w$ has support $S$, and pooling returns to support $\emptyset$.

In each case, $\tol$ bounds the error introduced by normalized aggregation. Exact computation gates are treated separately from this noise. If their finite-precision implementations also incur error, those gate errors must be bounded and propagated; input quantization invariance alone does not eliminate them.

We note that the norm bound on our aggregation gates is realizable: we can transform all of the above architectures into ones that rescale their inputs appropriately, as seen carefully with Set Transformers, up to the exponent size of a float. 

\end{proof}

\begin{remark}[Stacked DeepSet realization]
\label{rem:stacked-deepset}
        Every $\SC_1$ circuit, and therefore notably the compiled circuit from \Cref{thm:result1}, can be realized by a stacked DeepSet. Each value at support $\{i\}$ can be a shared feature for an individual datapoint, and the aggregation corresponds to the DeepSet mean. All parameter accounting stays the same.
\end{remark}

\begin{remark}[Noiseless Multiset Encoding]
\label{rem:noiseless-encoding}
Encode $x_i\in\{0,1\}^{d_1}$ by $z_i=\sum_{j=0}^{d_1-1}2^jx_{i,j+1}$, and set $q=2^{d_1}-1$, $B=n+1$. At $\tol=0$, aggregate the bounded values $B^{z_i-q}$:
\[
    A=\frac1n\sum_i B^{z_i-q},\qquad nB^qA=\sum_{z=0}^q m_zB^z,
\]
where $m_z$ is the multiplicity of $z$. Since $0\leq m_z\leq n=B-1$, no digits carry, and the base-$B$ representation determines the entire multiset. On boolean input,
\[
    B^{z_i-q}=\prod_{j=0}^{d_1-1}\bigl(B^{-2^j}+(1-B^{-2^j})x_{i,j+1}\bigr).
\]
Each factor lies in $[0,1]$, so the encoding uses $O(d_1)$ addition and multiplication gates and respects the aggregation input bound. Its constants and output require extremely fine precision. This is an information-encoding construction, not a claim that arbitrary decoding is efficient over a fixed Lipschitz gate set.
\end{remark}

\begin{remark}[Propagated Error]
\label{rem:propagated-error}
Let $Q_b$ be an input quantizer with $\|X-Q_b(X)\|\leq\Delta_b$. For an $L_f$-Lipschitz target, quantization contributes at most $L_f\Delta_b$ to the error. For noisy aggregate coordinates indexed by $s$, let $\Lambda_s$ bound downstream output sensitivity to an additive perturbation at coordinate $s$, uniformly on the reachable domain. A telescoping comparison with the noiseless execution gives
\[
    |a(X)-a_0(X)|\leq\tol\sum_s\Lambda_s.
\]
If there are $D$ noisy stages and sensitivity to a sup-norm perturbation at each stage is at most $L$, this is at most $LD\tol$. The downstream sensitivities must be established separately: local Lipschitz constants may multiply along a path, and polynomial circuit size alone does not imply $o(1)$ propagated error. For exact bit extraction followed by exact source gates, compilation itself introduces no numerical error on the encoded domain.
\end{remark}

\begin{remark}[Rounding and integer extraction]
\label{rem:rounding}
Throughout the appendix we use two notational shorthands for rounding noisy aggregates. The first is the single-bit rounding function
\[
    \rho(x) = \ind{x \ge 1/2},
\]
implemented by the ReLU subcircuit $\min(1, \max(0, K(x - 1/2)))$ with $K = 1/\mu$, where reachable inputs stay at least $\mu > 0$ from $1/2$. For $nA$ with $\tol \le (1-\gamma)/(2n)$, we have $\mu \ge \gamma/2$, so $K = 2/\gamma$ suffices. The subcircuit agrees with $\rho$ exactly on these inputs. We use $\rho$ both as a single-bit indicator and, by abuse of notation, as a multi-bit integer extractor: when an aggregate value $nA$ is known to lie within $\delta < 1/2$ of an integer $k \in [0, r]$, we write $\rho(nA)$ for the integer $k$ itself. This is implemented by extracting the binary representation of $k$ bit-by-bit, MSB first: each bit is a single ReLU-sharpened threshold whose threshold position depends on the previously extracted bits (a Lipschitz function of those bits), giving $O(\log r)$ Lipschitz gates and depth $O(\log r)$ per integer extraction. All integer extractions used in our algorithms are of this form with $r \le n^2$, so each costs $O(\log n)$ orbits at the support of the aggregate.
\end{remark}

\begin{remark}[Precision of Extraction Parameters]
\label{rem:extraction-bits}
The largest aggregation rescaling is $n^2$. For explicit bit accounting, fix $0<\gamma<1$ and use $\tol\leq(1-\gamma)/(2n)$ for arity-$1$ extraction and $\tol\leq(1-\gamma)/(2n^2)$ for arity-$2$ extraction. Rescaled aggregates then stay at least $\gamma/2$ from the rounding boundaries. ReLU rounding gadgets can use slopes polynomial in $n$ and $\gamma^{-1}$, with rational coefficients described using $O(\log n)$ bits for fixed $\gamma$. Counting these extraction coefficients in bits adds a logarithmic factor absorbed by $\tilde O$; the source network retains its original numerical description lengths.
\end{remark}

\begin{remark}[Boolean operations and support-$\emptyset$ arithmetic]
\label{rem:boolean}
On boolean values, $\mathcal G$ implements $\mathrm{AND}(x,y) = xy$, $\mathrm{NOT}(x) = 1-x$, and multiplexing $xc+y(1-c)$ exactly. Comparisons, addition, division with remainder, and $\gcd$ on $O(\log n)$-bit integers therefore use $\mathrm{polylog}(n)$ exact gates. A comparator in a sorting network on $O(\log n)$-bit records uses $O(\log n)$ gates. At support $\emptyset$, each gate is its own orbit and contributes once to $\psize$.
\end{remark}

\section{Weisfeiler--Leman, Formally}
\label{app:wl-barrier}

\begin{remark}[Bounded supports \cite{anderson2014symmetriccircuitsfixedpointlogics}]
\label{rem:support-convention}
If a gate admits a support of size at most $k$ and $n>2k$, its minimum-size support is unique. If $S,T$ are supports with $|S|,|T|\le k$, then $S\cap T$ is a support: We may take $\Fix(S)$ and $\Fix(T)$ to generate $\Fix(S\cap T)$. If we choose a point outside $S\cup T$; transpositions within $[n]\setminus S$ and within $[n]\setminus T$ connect all points outside $S\cap T$ and generate the larger group. Conjugation then gives $\supp(\rho(\sigma,g))=\sigma\supp(g)$.
\end{remark}

\begin{definition}[Color refinement, WL-equivalence, WL profile]
\label{def:wl}
Let $G$ be an input of arity at most $2$, with vertex labels $V$ and edge labels $E$. \emph{Color refinement} starts from $c^{(0)}(v) = (V(v),E(v,v))$ and iterates
\[
    c^{(r+1)}(v) = \Bigl(c^{(r)}(v),\ \{\!\{\,(c^{(r)}(u),\ E(v,u),\ E(u,v)) : u \ne v\,\}\!\}\Bigr)
\]
until the partition of $[n]$ stops changing. We call the resulting $c^\star$ the \emph{WL-stable coloring}. Two inputs are \emph{WL-equivalent}, written $G \sim_\WL G'$, if refinement on their disjoint union assigns each stable color to equally many vertices in $G$ and $G'$. A function is \emph{WL-invariant} if it is constant on these equivalence classes.

The \emph{WL profile} records the stable class sizes $n_k$ and, for each pair of classes $(k,k')$ and labels $(a,b)$, the number of ordered pairs $(u,v)$ with $c^\star(u) = k$, $c^\star(v) = k'$, $E(u,v) = a$, and $E(v,u) = b$.
\end{definition}

This joint refinement tracks both edge directions and agrees with standard 1-WL on undirected input. The $k$-WL test similarly refines $k$-tuples \cite{Cai1992}; we write $\sim_{k\text{-WL}}$ for its equivalence relation. We restate the WL barrier.

\begin{nonlemma}[\ref{lem:wl-barrier}, restated]
Let $C$ be a noisy symmetric circuit on input of arity at most $2$, with support size at most $2$ and computation gates of arity at most $a$. Suppose $n > \max(4,a+3)$. If $C$ computes $f$, then $f(G) = f(G')$ whenever $G \sim_\WL G'$. If $C$ computes $f$ within error $\varepsilon$, then $|f(G) - f(G')| \le 2\varepsilon$ for such $G,G'$.
\end{nonlemma}

\paragraph{Types.} Run joint $\WL$ on the disjoint union of $G,G'$ and let $c^\star$ be the stable coloring. For distinct $u,v$, define
\[
    \mathrm{type}_G(u,v) := (c^\star(u),c^\star(v),E(u,v),E(v,u)).
\]
Set $\mathrm{type}_G(u) := c^\star(u)$, and give the empty tuple a single type. We use three facts.

\emph{Fact 1.} By stability, $c^\star(u)$ determines the multiset $\{\!\{\mathrm{type}_G(u,w) : w \ne u\}\!\}$. If $G \sim_\WL G'$, their global multisets of vertex types agree. Their multisets of pair types also agree, by taking the union of the per-vertex multisets.

\emph{Fact 2.} Let $\bar s$ enumerate $S$, where $|S| \le 2$, and let $\bar t$ have at most two distinct entries. Write $X_G(\bar s,\bar t)$ for the multiset of types of tuples obtained from $\bar t$ by fixing its entries in $S$ and replacing the remaining entries by distinct points outside $S$. If $G \sim_\WL G'$ and $\mathrm{type}_G(\bar s) = \mathrm{type}_{G'}(\sigma\bar s)$, then
\[
    X_G(\bar s,\bar t) = X_{G'}(\sigma\bar s,\sigma\bar t).
\]
To see this, start with the global or per-vertex multisets of Fact 1 and remove terms in which a new point lies in $S$, using inclusion--exclusion. The removed terms are determined by the type of $\bar s$ and its per-vertex multisets.

\emph{Fact 3.} For $n > \max(4,a+3)$, a computation gate reads only gates whose supports are contained in its own. Supports of size at most $2$ are unique and equivariant for $n>4$ (\Cref{rem:support-convention}). If $g$ with support $S$ reads $h$ with $\supp(h) \not\subseteq S$, then every $\rho(\pi,h)$ with $\pi \in \Fix(S)$ is also an input of $g$. Their supports take at least $n-3 > a$ distinct values, contradicting the arity bound. The inputs of a noisy sum gate likewise form a union of $\Fix(S)$-orbits.

\begin{proof}[Proof of \Cref{lem:wl-barrier}]
Fix $G \sim_\WL G'$ and evaluate with $\eta \equiv 0$. Write $\sigma H$ for the relabeled input satisfying $(\sigma H)(\sigma x) = H(x)$. We prove by induction on depth that, for every gate $g$, permutation $\sigma$, enumeration $\bar s$ of $\supp(g)$, and inputs $H,H'$ in the WL class of $G$,
\[
    \mathrm{type}_H(\bar s) = \mathrm{type}_{H'}(\sigma\bar s)
    \quad\Longrightarrow\quad
    \mathrm{val}_g(H) = \mathrm{val}_{\rho(\sigma,g)}(H').
\]

\emph{Input and constant gates.} The type records every input label on the support: vertex and self-loop labels appear in the initial colors, and labels between distinct vertices appear in the pair type. Thus corresponding input gates agree. Constant gates agree by symmetry.

\emph{Computation gates.} By Fact 3, every input $h_\ell$ has support contained in $\supp(g)$, so its type is determined by the type of $\bar s$. The induction hypothesis gives equal values at corresponding inputs, and the gates compute the same function.

\emph{Noisy sum gates.} Let $S = \supp(g)$, and consider one $\Fix(S)$-orbit $O$ of inputs, with representative $h$ and an enumeration $\bar t$ of $\supp(h)$. The map
\[
    \pi\bar t \longmapsto \rho(\pi,h), \qquad \pi \in \Fix(S),
\]
is well defined: permutations agreeing on $\bar t$ differ by an element of $\Fix(S \cup \supp h)$, which fixes $h$. It is onto $O$ with a common fiber size $m_O$, independent of the input. By induction, the value of $\rho(\pi,h)$ on $H$ depends only on $\mathrm{type}_H(\pi\bar t)$; write this dependence as $F_h$. Hence
\[
    \sum_{h' \in O}\mathrm{val}_{h'}(H)
    = \frac1{m_O}\sum_{\theta \in X_H(\bar s,\bar t)}F_h(\theta).
\]
The corresponding orbit at $\rho(\sigma,g)$ has the same fiber size and, by induction, the same function $F_h$. Fact 2 therefore gives equal sums. Summing over the input orbits and dividing by the common fan-in proves the claim.

The output has empty support, so its values on $G,G'$ agree. Since zero noise is admissible, exact computation gives $f(G) = f(G')$; computation within $\varepsilon$ gives $|f(G) - f(G')| \le 2\varepsilon$.
\end{proof}

\begin{proof}[Proof of \Cref{prop:sgd-wl-invariant}]
It suffices to show that $f_\theta$ and its parameter derivatives agree on $x_i,x'_i$ for every $\theta,i$. The loss gradients then agree at every step, so identical updates give identical trajectories. The values agree by \Cref{lem:wl-barrier}.

For a derivative with respect to $\theta_j$, add a tangent gate at each gate's support and use forward-mode differentiation. Computation gates apply the chain rule; sum gates average their input tangents. Input tangents are $0$, while constant gates have tangent $1$ on parameter orbit $j$ and $0$ elsewhere. At nondifferentiable points, use the same fixed derivative convention in both executions.

The augmented circuit is symmetric, has the same support bound, and has bounded arity. The proof of \Cref{lem:wl-barrier} uses only symmetry and bounded arity, so it also applies to these derivative gates, even if their functions are discontinuous. For sufficiently large $n$, the output tangents therefore agree on $x_i,x'_i$. Forward-mode differentiation and backpropagation compute the same sums of products of local derivatives along paths, so the backpropagated gradients agree as well.
\end{proof}

\section{Proof of Theorem \ref{thm:result1}}
\label{app:result1}

\subsection{Formal Algorithm Description}

\begin{algorithm}[H]
\caption{Multiset Extraction}
\label{alg:multiset-extraction}
\begin{algorithmic}[1]
\Require Arity-1 input $x_1, \ldots, x_n \in \{0,1\}^{d_1}$ at supports $\{i\}$
\Ensure A canonical support-$\emptyset$ encoding of $\{\!\{x_1, \ldots, x_n\}\!\}$
\State Initialize $\mathrm{uncounted}_i \gets 1$ for all $i$ at support $\{i\}$
\State $S \gets $ empty list at support $\emptyset$
\For{$t = 1, 2, \ldots, n$}
    \State Reset $\mathrm{alive}_i \gets \mathrm{uncounted}_i$ at support $\{i\}$
    \State $p \gets \varepsilon$ at support $\emptyset$
    \For{$j = 1, 2, \ldots, d_1$}
        \State Aggregate at support $\emptyset$:
        \Statex \hspace{\algorithmicindent}\quad
            $A \gets \tfrac{1}{n}\sum_{i=1}^n \mathrm{alive}_i \cdot \mathrm{uncounted}_i \cdot x_{i,j} + \eta$,\quad $|\eta| \le \tol$
        \State $\mathrm{next\_bit} \gets 1$ if $\rho(nA) \ge 1$ else $0$
            \Comment{$\rho$ as single-bit indicator (1 orbit)}
        \State $p \gets p \cdot \mathrm{next\_bit}$
        \State Update $\mathrm{alive}_i \gets \mathrm{alive}_i \cdot \ind{x_{i,j} = \mathrm{next\_bit}}$ at support $\{i\}$
            \Comment{$\mathrm{next\_bit}$ broadcast from support $\emptyset$}
    \EndFor
    \State Aggregate at support $\emptyset$:
    \Statex \hspace{\algorithmicindent}\quad
        $C \gets \tfrac{1}{n}\sum_{i=1}^n \mathrm{alive}_i \cdot \mathrm{uncounted}_i + \eta'$
    \State $\mathrm{count} \gets \rho(nC)$
        \Comment{$\rho$ as multi-bit integer extractor; $O(\log n)$ orbits, see \Cref{rem:rounding}}
    \State \textbf{if} $\mathrm{count} > 0$ \textbf{then} append $(p, \mathrm{count})$ to $S$
    \State Update $\mathrm{uncounted}_i \gets \mathrm{uncounted}_i \cdot (1 - \mathrm{alive}_i)$ at support $\{i\}$
\EndFor
\State \Return $S$ as the lexicographically \emph{descending} list of (prefix, multiplicity) pairs
\end{algorithmic}
\end{algorithm}

\textbf{Remark.} We store $S$ in a fixed list of $n$ slots, writing iteration $t$ to slot $t$. Once all distinct strings have been counted, later slots have $\mathrm{count} = 0$. Each per-element update depends only on $x_i$ and the current prefix $p$, so it stays at support $\{i\}$. The margin $1/n$ makes $\tol < 1/(2n)$ sufficient for exact rounding.

To feed a neural network, we must expand $S$ into an $n \times d_1$ array, repeating each string according to its multiplicity. Direct multiplexing over all $n$ entries for each output slot would cost $\Theta(n^2d_1)$ support-$\emptyset$ gates. We instead unfold by aggregation over the input (\Cref{lem:unfold}).

\subsection{Analysis}

\begin{lemma}
\label{lem:alg1-correctness}
When $\tol < 1/(2n)$, on input $x_1, \ldots, x_n \in \{0,1\}^{d_1}$ the circuit of \Cref{alg:multiset-extraction} returns the list $S$ of distinct strings appearing among $x_1, \ldots, x_n$ paired with their multiplicities, in lexicographically descending order.
\end{lemma}
 
\begin{proof}
Define the following loop invariants for iteration $t = 1, 2, \ldots, n$ of the outer loop, evaluated immediately before its first statement:
 
\begin{enumerate}
    \item[(I1)] $\mathrm{uncounted}_i \in \{0, 1\}$, and $\mathrm{uncounted}_i = 1$ iff $x_i$ has not been emitted in iterations $1, \ldots, t-1$.
    \item[(I2)] The list $S$ contains, in lexicographically descending order, exactly one entry $(p, c)$ for each distinct string $p$ among $\{x_i : \mathrm{uncounted}_i = 0\}$, with $c$ equal to its multiplicity in the original input.
\end{enumerate}
 
Both hold at $t = 1$ (all $\mathrm{uncounted}_i = 1$, $S = \emptyset$). We show they are preserved across one iteration, and that the prefix $p$ computed in iteration $t$ is the lexicographical maximum of the currently-uncounted strings (if any exists).
 
\emph{Inner loop correctness.} We show by induction on $j = 0, 1, \ldots, d_1$ that after processing bits $1, \ldots, j$:
 
\begin{enumerate}
    \item[(J1)] $\mathrm{alive}_i = 1$ iff $\mathrm{uncounted}_i = 1$ and $x_i$ agrees with $p$ on its first $j$ bits.
    \item[(J2)] $p$ is a length-$j$ prefix extendable to some uncounted $x_i$, and is lexicographical maximum among such prefixes.
\end{enumerate}
 
Base case ($j = 0$): $\mathrm{alive}_i = \mathrm{uncounted}_i$ by the reset, and $p = \varepsilon$. (J1) and (J2) hold trivially.
 
Inductive step ($j \to j+1$): The aggregate $A$ computed in iteration $j+1$ equals $k/n + \eta$ with $|\eta| \le \tol$, where
\[
    k = \#\{i : \mathrm{alive}_i = 1 \text{ and } x_{i, j+1} = 1\}.
\]
Since $|n\eta| \le n \tol < 1/2$, the single-bit threshold $\rho(nA) \ge 1$ recovers $\ind{k \ge 1}$ exactly. Thus $\mathrm{next\_bit} = 1$ iff $k \ge 1$, iff some currently alive $x_i$ has its $(j+1)$-th bit equal to 1. Extending $p$ by $\mathrm{next\_bit}$ therefore preserves lexicographical maximality (J2) and, via the update $\mathrm{alive}_i \gets \mathrm{alive}_i \cdot \ind{x_{i, j+1} = \mathrm{next\_bit}}$, preserves (J1).
 
\emph{End of inner loop.} After $j = d_1$: by (J1), $\mathrm{alive}_i = 1$ iff $\mathrm{uncounted}_i = 1$ and $x_i = p$; by (J2), $p$ is the lexicographical maximum string among $\{x_i : \mathrm{uncounted}_i = 1\}$ (or there is no such $x_i$, in which case all $\mathrm{alive}_i = 0$).
 
\emph{Count aggregation.} The aggregate $C = k'/n + \eta'$ with
\[
    k' = \#\{i : \mathrm{alive}_i \cdot \mathrm{uncounted}_i = 1\} = \#\{i : x_i = p, \mathrm{uncounted}_i = 1\}.
\]
Again $\rho(nC) = k'$ exactly via the multi-bit integer extractor of \Cref{rem:rounding}, so $\mathrm{count} = k'$ is the multiplicity of $p$ among uncounted inputs.
 
\emph{Update.} Setting $\mathrm{uncounted}_i \gets \mathrm{uncounted}_i \cdot (1 - \mathrm{alive}_i)$ marks exactly those $i$ with $x_i = p$ as counted. (I1) for iteration $t+1$ follows.
 
If $\mathrm{count} > 0$, appending $(p, \mathrm{count})$ to $S$ adds the string $p$ with its true multiplicity, maintaining (I2). Since $p$ is lexicographical maximum among uncounted strings and all strings already in $S$ are strictly lexicographically greater (they were extracted in earlier iterations), the append preserves lexicographically descending order.
 
\emph{Termination.} Each iteration with $\mathrm{count} > 0$ counts at least one previously-uncounted string. Starting with $n$ uncounted strings, after $n$ iterations all are counted. Subsequent iterations (if any) produce $\mathrm{count} = 0$ and leave $S$ unchanged.
 
Therefore $S$ is the lexicographically descending list of (distinct string, multiplicity) pairs comprising the input multiset.
\end{proof}
 
\emph{Remark.} The bound $\tol < 1/(2n)$ is tight: at $\tol = 1/(2n)$, the adversary can set $\eta = 1/(2n)$ when $k = 0$, yielding $nA = 1/2$ and a rounding tie that may flip $\mathrm{next\_bit}$.

\begin{lemma}
\label{lem:alg1-param-count}
\Cref{alg:multiset-extraction} admits a noisy symmetric circuit in $\SC_1^\tol$ of parameter size $O(n d_1 + n \log n) = \tilde O(n d_1)$. 
\end{lemma}
 
\begin{proof}
Each outer iteration $t = 1, \ldots, n$ contributes the following orbits:
 
\begin{itemize}
    \item One support-$\{i\}$ orbit of $n$ gates to reset $\mathrm{alive}_i \gets \mathrm{uncounted}_i$.
    \item For each of $d_1$ inner iterations: one support-$\emptyset$ orbit for the aggregate $A$, one support-$\emptyset$ orbit for $\mathrm{next\_bit}$ (a single-bit $\rho$, one Lipschitz gate), one support-$\emptyset$ orbit appending $\mathrm{next\_bit}$ to $p$, and one support-$\{i\}$ orbit of $n$ gates updating $\mathrm{alive}_i$.
    \item One support-$\emptyset$ orbit for the aggregate $C$, $O(\log n)$ support-$\emptyset$ orbits for the multi-bit integer extraction $\mathrm{count} = \rho(nC) \in [0, n]$ (per \Cref{rem:rounding}), one (conditional) append of $(p, \mathrm{count})$ to $S$, and one support-$\{i\}$ orbit updating $\mathrm{uncounted}_i$.
\end{itemize}
 
Each outer iteration therefore contributes $O(d_1 + \log n)$ orbits at support $\emptyset$ and $O(d_1)$ at support $\{i\}$. Over $n$ outer iterations, the parameter size is $O(n d_1 + n \log n) = \tilde O(n d_1)$.

\end{proof}

\begin{lemma}[Unfolding by aggregation]
\label{lem:unfold}
Let $\tol < 1/(2n)$, and let $S = ((p_t,\mathrm{count}_t))_{t=1}^n$ be the output of \Cref{alg:multiset-extraction}. From $S$ and the input, an $\SC_1^\tol$ circuit of parameter size $O(nd_1+n\log n)$ computes the input array $(z_1,\ldots,z_n)$ in lexicographically descending order, with multiplicity, at support $\emptyset$.
\end{lemma}
\begin{proof}
At support $\emptyset$, compute $C_t = \sum_{t'<t}\mathrm{count}_{t'}$ using $O(n\log n)$ orbits. The string $p_t$ occupies positions $C_t < r \le C_t+\mathrm{count}_t$ in the sorted array.

At support $\{i\}$, compute $e_{i,t} = \ind{x_i=p_t}\ind{\mathrm{count}_t>0}$ using $O(nd_1)$ orbits shared across $i$. Exactly one entry matches $x_i$. We can therefore compute its starting position and multiplicity as
\[
    \mathrm{lo}_i = \sum_t e_{i,t}C_t,
    \qquad
    c_i = \sum_t e_{i,t}\mathrm{count}_t,
\]
using $O(n\log n)$ orbits. For each output position $r$, compute $a_{i,r} = \ind{\mathrm{lo}_i<r\le\mathrm{lo}_i+c_i}$ in $O(\log n)$ orbits. Then set
\[
    z_{r,j} = \ind{\tfrac1n\textstyle\sum_i a_{i,r}x_{i,j}+\eta \ \ge\ \tfrac1{2n}}
\]
for each bit $j$. The selected $x_i$ are exactly the copies of $z_r$. Thus the noiseless aggregate is $0$ when $z_{r,j}=0$ and at least $1/n$ when $z_{r,j}=1$, so the threshold is exact under $\tol<1/(2n)$. These final aggregations use $O(nd_1)$ orbits.
\end{proof}

\begin{nontheorem}[\ref{thm:result1}, restated]
\label{thm:result1-restated}
Let $U_1$ be the class of symmetric functions $f : (\{0,1\}^{d_1})^n \to \R$. For every neural network $h$ of size $C_h$ (\Cref{def:nn}) that computes $f \in U_1$, and every $\tol < 1/(2n)$, there is an $\SC_1^\tol$ circuit of parameter size $C_h + \tilde O(n d_1)$ that computes $f$ exactly on the boolean domain.
\end{nontheorem}
 
\begin{proof}

\emph{Construction.} We use three stages:
\begin{enumerate}
    \item Run \Cref{alg:multiset-extraction} to obtain $S$ at support $\emptyset$.
    \item Unfold $S$ into the sorted array of $nd_1$ bits by \Cref{lem:unfold}.
    \item Replicate $h$ gate for gate at support $\emptyset$, replacing its input gates by the corresponding outputs of stage 2.
\end{enumerate}

\emph{Correctness and accuracy.} Let $\pi\cdot x$ be the input sorted in lexicographically descending order. By \Cref{lem:alg1-correctness,lem:unfold}, the first two stages recover $\pi\cdot x$ exactly under $\tol<1/(2n)$. Since $f$ is symmetric and $h$ computes $f$,
\[
    h(\pi\cdot x) = f(\pi\cdot x) = f(x).
\]
The gates of $h$ are exact, so this holds for every noise realization.

\emph{Parameter size.} Stages 1 and 2 use $\tilde O(nd_1)$ orbits, and stage 3 adds at most $C_h$, all at support $\emptyset$.

\end{proof}

\section{Proof of Theorem \ref{thm:result2}}
\label{app:result2}

\subsection{Formal Algorithm Description}

We first introduce a variant of \Cref{alg:multiset-extraction} for the multiset extraction of arity-$2$ input possible in $\SC_2^\tau$.

\begin{algorithm}[H]
\caption{Arity-2 Multiset Extraction}
\label{alg:multiset-2}
\begin{algorithmic}[1]
\Require Arity-2 input $y : [n]^2 \to \{0, 1\}^{d_2}$ at supports $\{u, v\}$
\Ensure A canonical support-$\emptyset$ list of (string, multiplicity) pairs for $\{\!\{y(u, v) : (u, v) \in [n]^2\}\!\}$
\State Initialize $\mathrm{uncounted}_{u,v} \gets 1$ for all $(u, v)$ at support $\{u, v\}$
\State $S \gets $ empty list at support $\emptyset$
\For{$t = 1, 2, \ldots, n^2$}
    \State Reset $\mathrm{alive}_{u,v} \gets \mathrm{uncounted}_{u,v}$ at support $\{u, v\}$
    \State $p \gets \varepsilon$ at support $\emptyset$
    \For{$j = 1, 2, \ldots, d_2$}
        \State Aggregate at support $\emptyset$:
        \Statex \hspace{\algorithmicindent}\quad
            $A \gets \tfrac{1}{n^2}\sum_{(u,v)} \mathrm{alive}_{u,v} \cdot \mathrm{uncounted}_{u,v} \cdot y_{u,v,j} + \eta$,\quad $|\eta| \le \tol$
        \State $\mathrm{next\_bit} \gets 1$ if $\rho(n^2 A) \ge 1$ else $0$
        \State $p \gets p \cdot \mathrm{next\_bit}$
        \State Update $\mathrm{alive}_{u,v} \gets \mathrm{alive}_{u,v} \cdot \ind{y_{u,v,j} = \mathrm{next\_bit}}$ at support $\{u, v\}$
    \EndFor
    \State Aggregate at support $\emptyset$:
    \Statex \hspace{\algorithmicindent}\quad
        $C \gets \tfrac{1}{n^2}\sum_{(u,v)} \mathrm{alive}_{u,v} \cdot \mathrm{uncounted}_{u,v} + \eta'$
    \State $\mathrm{count} \gets \rho(n^2 C)$
    \State \textbf{if} $\mathrm{count} > 0$ \textbf{then} append $(p, \mathrm{count})$ to $S$
    \State Update $\mathrm{uncounted}_{u,v} \gets \mathrm{uncounted}_{u,v} \cdot (1 - \mathrm{alive}_{u,v})$ at support $\{u, v\}$
\EndFor
\State \Return $S$
\end{algorithmic}
\end{algorithm}

\textbf{Remark.} This has structure parallel to \Cref{alg:multiset-extraction} with state bits now at support $\{u, v\}$ and aggregations over $[n]^2$; the noise requires $\tol < 1/(2n^2)$. With $n^2 d_2$ inner iterations, the parameter cost is $\tilde O(n^2 d_2)$.

\begin{lemma}
\label{lem:alg2-correctness}
When $\tol < 1/(2n^2)$, \Cref{alg:multiset-2} returns the lexicographically descending list of (distinct string, multiplicity) pairs comprising the input multiset $\{\!\{y(u,v) : (u,v) \in [n]^2\}\!\}$. The circuit has parameter size $\tilde O(n^2 d_2)$.
\end{lemma}

\begin{proof}
The proof is identical to the proof of \Cref{lem:alg1-correctness} with $n$ replaced by $n^2$ and state bits indexed by ordered pairs at support $\{u, v\}$. The threshold $\tol < 1/(2n^2)$ suffices because each aggregate now sums over $n^2$ terms. The parameter-count argument of \Cref{lem:alg1-param-count} adapts verbatim, giving $O(n^2 d_2 + n^2 \log n) = \tilde O(n^2 d_2)$ orbits.
\end{proof}

We now introduce a few relevant subroutines for the input reconstruction procedure.

\begin{algorithm}[H]
\caption{Label Canonicalization}
\label{alg:canon}
\begin{algorithmic}[1]
\Require Vertex label relation $V : [n] \to \{0, 1\}^{d_1}$ at supports $\{v\}$; edge label relation $E : [n]^2 \to \{0, 1\}^{d_2}$ at supports $\{u, v\}$
\Ensure Canonical integer indices $\bar V : [n] \to [n]$ at supports $\{v\}$ and $\bar E : [n]^2 \to [n^2]$ at supports $\{u, v\}$
\State Apply \Cref{alg:multiset-2} to $E(\cdot, \cdot)$, yielding a lexicographically descending list $L_E$ of $\le n^2$ distinct edge labels at support $\emptyset$
\For{each $(u, v) \in [n]^2$ \textbf{in parallel at support $\{u, v\}$}}
    \State $\bar E(u, v) \gets $ index of $E(u, v)$ in $L_E$
    \EndFor
\State \emph{Form the augmented vertex label} $W(v) := (V(v), \bar E(v, v))$ at supports $\{v\}$
    \Comment{$\bar E(v, v)$ has support $\{v, v\} = \{v\}$}
\State Apply \Cref{alg:multiset-extraction} to $W(\cdot)$, yielding a lexicographically descending list $L_W$ of $\le n$ distinct augmented vertex labels at support $\emptyset$
\For{each $v \in [n]$ \textbf{in parallel at support $\{v\}$}}
    \State $\bar V(v) \gets $ index of $W(v)$ in $L_W$
        \Comment{$\bar V$ now encodes both the vertex label and self-loop label}
\EndFor
\State \Return $\bar V, \bar E$
\end{algorithmic}
\end{algorithm}

\begin{lemma}
\label{lem:canon-correctness}
When $\tol < 1/(2n^2)$, \Cref{alg:canon} produces $\bar V : [n] \to [n]$ at supports $\{v\}$ and $\bar E : [n]^2 \to [n^2]$ at supports $\{u, v\}$ such that:
\begin{itemize}
    \item $\bar E(u, v) = \bar E(u', v') \iff E(u, v) = E(u', v')$;
    \item $\bar V(u) = \bar V(v) \iff (V(u), E(u, u)) = (V(v), E(v, v))$.
\end{itemize}
The circuit has parameter size $\tilde O(n^2 d_2 + n d_1)$.
\end{lemma}
 
\begin{proof}
\Cref{lem:alg2-correctness} applied to $E$ gives a canonical lexicographically descending list $L_E$ of distinct edge labels. For each $(u, v)$ at support $\{u, v\}$, the index of $E(u, v)$ in $L_E$ is well-defined and computable by $O(n^2)$ comparisons of $d_2$-bit strings between $E(u,v)$ (at support $\{u, v\}$) and each $L_E[k]$ (at support $\emptyset$); this is a support-$\{u, v\}$ quantity. Therefore, $\bar E$ is well-defined. The cost is $\tilde O(n^2 d_2)$ orbits for both \Cref{alg:multiset-2} and the comparisons.
 
For $\bar V$: each $v$ at support $\{v\}$ reads its self-loop label $\bar E(v, v)$ (support $\{v, v\} = \{v\}$) and concatenates with $V(v)$ to form the augmented label $W(v)$ of 
$d_1 + 2\lceil \log_2 n \rceil$ bits. \Cref{lem:alg1-correctness} applied to $W$ gives a canonical list $L_W$. The index lookup for each $v$ contributes $O(n)$ comparisons, using $\tilde O(n d_1)$ orbits at support $\{v\}$. The total is therefore $\tilde O(n^2d_2+nd_1)$.
\end{proof}

\begin{algorithm}[H]
\caption{WL Refinement}
\label{alg:signature}
\begin{algorithmic}[1]
\Require Current coloring $c : [n] \to [n]$ at supports $\{v\}$; canonical edge labels $\bar E$ at supports $\{u, v\}$
\Ensure Signature $\tilde\sigma(v)$ at supports $\{v\}$ encoding
\Statex \qquad $\bigl(c(v),\ \{\!\{\, (c(u),\ \widetilde E(v, u)) : u \ne v \,\}\!\}\bigr)$
\Statex \qquad where $\widetilde E(v, u) = (\bar E(v, u),\ \bar E(u, v))$
\State Let $\ell\gets\lceil\log_2(n+1)\rceil+2\lceil\log_2(n^2+1)\rceil$
    \Comment{encode $c(u)\in[n]$ and both edge indices in $[n^2]$, including endpoints}
\For{each $v \in [n]$ \textbf{in parallel at support $\{v\}$}}
    \State Initialize $\mathrm{uncounted}_{u,v} \gets \ind{u \ne v}$ at support $\{u, v\}$
    \State $\sigma(v) \gets $ fixed-length list of $n - 1$ slots at support $\{v\}$
    \For{$t = 1, 2, \ldots, n - 1$}
        \State Reset $\mathrm{alive}_{u,v} \gets \mathrm{uncounted}_{u,v}$ at support $\{u, v\}$
        \State $p_v \gets \varepsilon$ at support $\{v\}$
        \For{$j = 1, 2, \ldots, \ell$}
            \State At support $\{u, v\}$ for each $u$, compute
            \Statex \hspace{\algorithmicindent}\quad
                $a_{u,v} \gets \mathrm{alive}_{u,v} \cdot \mathrm{uncounted}_{u,v} \cdot \bigl(\text{$j$-th bit of } \mathrm{enc}(c(u),\ \bar E(v, u),\ \bar E(u, v))\bigr)$
        \Statex \hspace{\algorithmicindent}\quad
            \Comment{all three fields readable at $\{u, v\}$: $c(u)$ at $\{u\}$, both $\bar E$'s at $\{u, v\}$}
            \State Aggregate at support $\{v\}$:
            \Statex \hspace{\algorithmicindent}\quad
                $B \gets \tfrac{1}{n}\sum_{u=1}^n a_{u,v} + \eta,\quad |\eta| \le \tol$
            \State $\mathrm{next\_bit}_v \gets 1$ if $\rho(n B) \ge 1$ else $0$
                \Comment{single-bit $\rho$ at support $\{v\}$}
            \State $p_v \gets p_v \cdot \mathrm{next\_bit}_v$
            \State Update $\mathrm{alive}_{u,v} \gets \mathrm{alive}_{u,v} \cdot \ind{\text{$j$-th bit} = \mathrm{next\_bit}_v}$ at support $\{u, v\}$
        \EndFor
        \State Aggregate at support $\{v\}$:
        \Statex \hspace{\algorithmicindent}\quad
            $C \gets \tfrac{1}{n}\sum_{u=1}^n \mathrm{alive}_{u,v} \cdot \mathrm{uncounted}_{u,v} + \eta'$
        \State $\mathrm{count}_v \gets \rho(n C)$
        \State $\sigma(v)[t] \gets (p_v,\ \mathrm{count}_v)$
            \Comment{appended unconditionally; padding slots have $\mathrm{count}_v = 0$}
        \State Update $\mathrm{uncounted}_{u,v} \gets \mathrm{uncounted}_{u,v} \cdot (1 - \mathrm{alive}_{u,v})$ at support $\{u, v\}$
    \EndFor
    \State $\tilde\sigma(v) \gets (c(v), \sigma(v))$
\EndFor
\State \Return $\tilde\sigma$
\end{algorithmic}
\end{algorithm}

\paragraph{Joint WL refinement.} The WL variant we use throughout \Cref{thm:result2} is the \emph{joint} (combined-direction) refinement of \Cref{def:wl}: for each pair $(v, u)$ the algorithm tracks both edge directions $\bigl(\bar E(v, u), \bar E(u, v)\bigr)$ as a single joint label. This refinement is at least as strong as either direction alone, reduces to standard 1-WL on undirected (symmetric) inputs, and captures any GNN expressivity possible on directed graphs.

\begin{lemma}
\label{lem:signature-correctness}
Assume \Cref{alg:signature} is run with $\mathrm{uncounted}_{u,v}$ initialized to $\ind{u \ne v}$. When $\tol < 1/(2n)$, the output $\tilde\sigma(v)$ encodes the pair
\[
    \Bigl(c(v),\ \{\!\{\, (c(u),\, \bar E(v, u),\, \bar E(u, v)) \,:\, u \ne v \,\}\!\}\Bigr),
\]
in a canonical (lexicographically descending fixed-width) form. Two vertices $v, v'$ satisfy $\tilde\sigma(v) = \tilde\sigma(v')$ if and only if $c(v) = c(v')$ and the two multisets above coincide.
\end{lemma}

\begin{proof}
The inner loop structure is that of \Cref{alg:multiset-extraction} with state bits indexed by $u$ at support $\{u, v\}$ (relative to the parallelized support-$\{v\}$ outer), aggregating at support $\{v\}$ over $n$ terms (with one masked by $\mathrm{uncounted}_{u,v} = 0$, namely $u = v$). The proof of \Cref{lem:alg1-correctness} adapts directly: at tolerance $\tol < 1/(2n)$, every $\rho$ recovers its target exactly. The output $\sigma(v)$ is the lexicographically descending $(n-1)$-slot encoding of the requested multiset; padding slots have the form $(0^\ell, 0)$ and are unambiguously distinguishable from real entries (which have $\mathrm{count}_v \ge 1$). Prepending $c(v)$ at support $\{v\}$ yields $\tilde\sigma(v)$. Canonicity of the multiset extraction gives the iff claim.
\end{proof}

\begin{algorithm}[H]
\caption{Rank-Based Color Update}
\label{alg:rank}
\begin{algorithmic}[1]
\Require Current coloring $c$ at supports $\{v\}$; canonical edge labels $\bar E$ at supports $\{u, v\}$
\Ensure New coloring $c'$ at supports $\{v\}$
\State Compute signatures $\tilde\sigma(v)$ for all $v$ via Algorithm~\ref{alg:signature}
\For{each $v \in [n]$ \textbf{in parallel at support $\{v\}$}}
    \State At support $\{u, v\}$ for each $u$:
    \Statex \hspace{\algorithmicindent}\quad
        $L_{u, v} \gets \ind{\tilde\sigma(u) \prec_{\text{lex}} \tilde\sigma(v)}$
            \Comment{bit-by-bit lex compare; $L_{v,v} = 0$ automatically}
    \State Aggregate at support $\{v\}$:
    \Statex \hspace{\algorithmicindent}\quad
        $R_v \gets \tfrac{1}{n} \sum_u L_{u, v} + \eta$
    \State $c'(v) \gets \rho(n R_v) + 1$
\EndFor
\State \Return $c'$
\end{algorithmic}
\end{algorithm}

\begin{algorithm}[H]
\caption{1-WL Iteration}
\label{alg:wl}
\begin{algorithmic}[1]
\Require Canonicalized labels $\bar V, \bar E$
\Ensure WL-stable coloring $c^\star$ at supports $\{v\}$
\State $c^{(0)} \gets \bar V$
\For{$r = 1, 2, \ldots, n$}
    \State $c^{(r)} \gets $ output of Algorithm~\ref{alg:rank} applied to $c^{(r - 1)}$
\EndFor
\State \Return $c^\star \gets c^{(n)}$ \Comment{evaluate all $n$ rounds}
\end{algorithmic}
\end{algorithm}

\begin{lemma}
\label{lem:wl-matches-standard}
Assume $\tol < 1/(2n^2)$. Let $\sim_r$ denote the equivalence relation on $[n]$ induced by $c^{(r)}$ in \Cref{alg:wl}: $u \sim_r v \iff c^{(r)}(u) = c^{(r)}(v)$. Then $\sim_r$ is exactly the equivalence relation obtained by running the $1$-WL refinement with combined-direction neighbor multiset $\widetilde E(v, u) = (\bar E(v, u), \bar E(u, v))$ for $r$ rounds. The returned $c^\star$ induces the $1$-WL-stable partition obtained by iterating the combined refinement to its fixed point starting from $\bar V$.

\end{lemma}
 
\begin{proof}
\emph{\Cref{alg:rank} is one round of combined $1$-WL refinement.} By \Cref{lem:signature-correctness}, $\tilde\sigma(v)$ is a canonical encoding of $(c(v), \{\!\{(c(u), \widetilde E(v, u)) : u \ne v\}\!\})$. \Cref{alg:rank} sets $c'(v) = \#\{u : \tilde\sigma(u) \prec_{\mathrm{lex}} \tilde\sigma(v)\} + 1$, an integer in $[1, n]$. Two vertices receive the same rank iff their signatures are equal. Therefore, $c'$ induces exactly the refinement of $c$ under the combined rule.
 
\emph{Stability by round $n$.} Each round strictly refines the partition or leaves it fixed, after which it stays fixed. There can be at most $n-1$ strict refinements, so $c^{(n)}$ induces a stable partition. The color names also stabilize: for $r \ge 1$,
\[
    c^{(r)}(v) = 1+\#\{u:c^{(r)}(u)<c^{(r)}(v)\}.
\]
Once the partition is stable, equal colors have equal signatures, and distinct signatures are ordered by their first component $c^{(r)}$. The next rank update therefore gives $c^{(r+1)}=c^{(r)}$, so we may evaluate all $n$ rounds.
 
\end{proof}

\begin{algorithm}[H]
\caption{WL Profile Extraction}
\label{alg:profile}
\begin{algorithmic}[1]
\Require WL-stable coloring $c^\star$ at supports $\{v\}$; canonical edge labels $\bar E$ at supports $\{u, v\}$; original vertex labels $V$ at supports $\{v\}$
\Ensure Block-size profile $\{n_k\}$, sparse edge-profile list $P$, self-loop label map $\{e_{\text{self}}(k)\}$, and vertex label map $\{V_{\text{lbl}}(k)\}$, all at support $\emptyset$
\State \emph{Block sizes:}
\For{$k = 1, 2, \ldots, n$}
    \State Aggregate at support $\emptyset$:
    \Statex \hspace{\algorithmicindent}\quad
        $A_k \gets \tfrac{1}{n} \sum_{v=1}^n \ind{c^\star(v) = k} + \eta$
    \State $n_k \gets \rho(n A_k) \in [0, n]$
\EndFor
\State \emph{Self-loop label per color:}
\For{each $k$ with $n_k > 0$}
    \For{each bit position $j=0,1,\ldots,\lceil\log_2(n^2+1)\rceil-1$}
        \State At each $v$ at support $\{v\}$, compute $b_v^{(j)} \gets \ind{c^\star(v) = k} \cdot \bigl(j\text{-th bit of } \bar E(v, v)\bigr)$
            \Comment{a value in $\{0, 1\}$}
        \State Aggregate at support $\emptyset$: $s^{(j)} \gets \tfrac{1}{n} \sum_{v=1}^n b_v^{(j)} + \eta$
        \State ($j$-th bit of $e_{\text{self}}(k)$) $\gets 1$ \textbf{if} $\rho(n s^{(j)}) \ge 1$ \textbf{else} $0$
        \Comment{detects a nonzero count}
    \EndFor
\EndFor
\State \emph{Vertex label per color:}
\For{each $k$ with $n_k > 0$}
    \For{each bit position $j = 0, 1, \ldots, d_1 - 1$}
        \State At each $v$ at support $\{v\}$, compute $\beta_v^{(j)} \gets \ind{c^\star(v) = k} \cdot \bigl(j\text{-th bit of } V(v)\bigr)$
        \State Aggregate at support $\emptyset$: $t^{(j)} \gets \tfrac{1}{n} \sum_{v=1}^n \beta_v^{(j)} + \eta$
        \State ($j$-th bit of $V_{\text{lbl}}(k)$) $\gets 1$ \textbf{if} $\rho(n t^{(j)}) \ge 1$ \textbf{else} $0$
    \EndFor
\EndFor
\State \emph{Joint edge profile via arity-2 multiset extraction:}
\State At each support-$\{u, v\}$ gate, form the tuple $z_{u,v} \gets (c^\star(u), c^\star(v), \bar E(u, v), \bar E(v, u))$
    \Comment{$O(\log n)$ bits; both edge directions accessible at $\{u, v\}$}
\State Apply \Cref{alg:multiset-2} to $z$, yielding a sparse list $P$ of $(\text{tuple},\ \text{count})$ pairs at support $\emptyset$
\State \Return $\{n_k\}, P, \{e_{\text{self}}(k)\}, \{V_{\text{lbl}}(k)\}$
\end{algorithmic}
\end{algorithm}

\paragraph{Slots.} We reconstruct $\tilde G$ entirely at support $\emptyset$, on internal \emph{slots} $\{0,\ldots,n-1\}$. These slots index the reconstructed arrays independently of the input vertices. Using input indices to assign consecutive color blocks would violate \Cref{def:symmetry}, since gates in one orbit must compute the same function. Each slot or slot pair has separate support-$\emptyset$ gates, so the parameter size of this stage equals its gate size.

\begin{algorithm}[H]
\caption{Slot Reconstruction}
\label{alg:recon}
\begin{algorithmic}[1]
\Require $\{n_k\}_{k \in [n]}$; the padded list $P$ of at most $n^2$ entries $e = ((k, k', a, b), \mathrm{count})$; $\{e_{\rm self}(k)\}_{k\in[n]}$
\Ensure A block $K(s)$ for every slot $s$, and a label index $\tilde E(s,t)$ for every slot pair $(s,t)$
\Statex \emph{Phase 1: slots.}
\State $\mathrm{start}[k] \gets \sum_{k' < k} n_{k'}$ for $k \in [n]$
\For{each slot $s$}
    \State $K(s) \gets$ the $k$ with $\mathrm{start}[k] \le s < \mathrm{start}[k] + n_k$;\quad $\mathrm{idx}(s) \gets s - \mathrm{start}[K(s)]$
\EndFor
\Statex \emph{Phase 2: table records.}
\For{each entry $e = ((k,k',a,b), \mathrm{count})$ of $P$}
    \If{$\mathrm{count}=0$}
        \State $w_e\gets0$ \Comment{padding}
    \ElsIf{$k < k'$}
        \State $w_e \gets \mathrm{count} \cdot \gcd(n_k, n_{k'}) / (n_k n_{k'})$ \Comment{integer by \Cref{lem:biregular}}
    \ElsIf{$k = k'$ and $a \le b$}
        \State $m \gets n_k$;\quad $d_e \gets (\mathrm{count} - m\,\ind{a = b = e_{\rm self}(k)}) / m$
        \State $w_e \gets 2d_e$ ($a<b$, $m$ even); $d_e$ ($a<b$, $m$ odd); $d_e$ ($a=b$, $m$ even); $d_e/2$ ($a=b$, $m$ odd)
    \Else
        \State $w_e \gets 0$ \Comment{$k > k'$, $a > b$ on the diagonal, or padding}
    \EndIf
    \State $\mathrm{lo}_e \gets \sum$ of $w_{e'}$ over earlier entries $e'$ of $P$ with the same $(k,k')$ \Comment{segmented prefix sum}
\EndFor
\Statex \emph{Phase 3: one query for each slot pair $(s,t)$ with $s\ne t$.}
\Statex Set $k_1=K(s)$, $k_2=K(t)$, $x=\mathrm{idx}(s)$, and $y=\mathrm{idx}(t)$.
\State If $k_1 < k_2$: key $(k_1, k_2, (y - x) \bmod \gcd(n_{k_1}, n_{k_2}))$; output the first label of the record
\State If $k_1 > k_2$: key $(k_2, k_1, (x - y) \bmod \gcd(n_{k_1}, n_{k_2}))$; output the second label of the record
\State If $k_1 = k_2$: key $(k_1, k_1, \kappa(x,y))$ with $\kappa$ as in \Cref{lem:block-realize}; output $T(x,y)$ as defined there
\State For each query, find the positive-width record with largest key $(k,k',\mathrm{lo}_e)$ not exceeding the query key:
\Statex \hspace{\algorithmicindent} Give width-$0$ records keys above all queries. Sort records and queries by key using Batcher's network \cite{10.1145/1468075.1468121}, placing records first at ties.
\Statex \hspace{\algorithmicindent} Scan in order, copying the last record to each query, then sort again by (queries first, $s,t$).
\State $\tilde E(s,s) \gets e_{\rm self}(K(s))$
\State \Return $K, \tilde E$
\end{algorithmic}
\end{algorithm}

\begin{algorithm}[H]

\caption{Compilation from NN to $\SC_2^\tol$}
\label{alg:result2}
\begin{algorithmic}[1]
\Require A neural network $h$ computing a 1-WL-invariant function $f \in U_2$
\Ensure An $\SC_2^\tol$ circuit computing $f$ exactly on the boolean domain
\State Run \Cref{alg:canon} to obtain $\bar V, \bar E$
\State Run \Cref{alg:wl} on $(\bar V, \bar E)$ to obtain $c^\star$
\State Run \Cref{alg:profile} on $(c^\star, \bar E)$ to obtain $(\{n_k\}, P, \{e_{\text{self}}(k)\}, \{V_{\text{lbl}}(k)\})$
\State Run \Cref{alg:recon} on $(\{n_k\}, P, \{e_{\text{self}}(k)\})$ to reconstruct $K,\tilde E$ on slots at support $\emptyset$
\State \emph{Unfold by aggregation.} For each slot $s$ and bit $j \in [d_1]$:
\Statex \hspace{\algorithmicindent}\quad $\tilde V_j(s) \gets \ind{\tfrac1n \sum_v \ind{c^\star(v) = K(s)}\, V_j(v) + \eta \ \ge\ \tfrac{1}{2n}}$
\Statex \hspace{\algorithmicindent} For each slot pair $(s,t)$ and bit $j \in [d_2]$:
\Statex \hspace{\algorithmicindent}\quad $\tilde E_j(s,t) \gets \ind{\tfrac1{n^2} \sum_{(u,v)} \ind{\bar E(u,v) = \tilde E(s,t)}\, E_j(u,v) + \eta \ \ge\ \tfrac{1}{2n^2}}$
\State Replicate $h$ gate for gate at support $\emptyset$, on the reconstructed input $(\tilde V_\cdot(s),\tilde E_\cdot(s,t))$
\State \Return the output
\end{algorithmic}
\end{algorithm}

\begin{lemma}[Explicit block realization]
\label{lem:block-realize}
Let $m \ge 1$, and let $\{d_{(a,b)}\}_{a\le b}$ be nonnegative integers satisfying
\[
    \sum_a d_{(a,a)}+2\sum_{a<b}d_{(a,b)} = m-1.
\]
If $m$ is odd, assume each $d_{(a,a)}$ is even. Fix a self-loop label $e_{\rm self}$. Order the pairs $(a,b)$, assign the widths $w_{(a,b)}$ of Phase 2 of \Cref{alg:recon}, and let $\mathrm{lo}_{(a,b)}$ be their prefix sums.

For local indices $x,y\in\{0,\ldots,m-1\}$, set $T(x,x)=e_{\rm self}$. For $x\ne y$, define a key $\kappa(x,y)$ as below, and let $(a,b)$ be the pair whose range $[\mathrm{lo}_{(a,b)},\mathrm{lo}_{(a,b)}+w_{(a,b)})$ contains that key.
\begin{itemize}
    \item \emph{$m$ odd (circulant).} Set $\delta=(y-x)\bmod m$ and $\kappa(x,y)=\min(\delta,m-\delta)-1$. Set $T(x,y)=a$ if $\delta\le(m-1)/2$, and $T(x,y)=b$ otherwise.
    \item \emph{$m$ even ($1$-factorization).} Set $q=m-1$, identify index $m-1$ with $\infty$ and the others with $\Z_q$, and define
    \begin{equation}
    \label{eq:matching-index}
        \kappa(x,y)=
        \begin{cases}
            y & x=\infty,\\
            x & y=\infty,\\
            (x+y)\cdot\tfrac{q+1}{2}\bmod q & \text{otherwise.}
        \end{cases}
    \end{equation}
    If $a=b$, set $T(x,y)=a$. Otherwise, set
    \[
        \beta=\mathrm{lo}_{(a,b)}
        +2\left\lfloor\frac{\kappa(x,y)-\mathrm{lo}_{(a,b)}}2\right\rfloor.
    \]
    Define $\mathrm{pos}_\beta(\infty)=0$ and, for $x\in\Z_q$ with $r=(x-\beta)\bmod q$,
    \[
        \mathrm{pos}_\beta(x)=
        \begin{cases}
            1 & r=0,\\
            r & r\ge2\text{ even},\\
            q-r+1 & r\text{ odd}.
        \end{cases}
    \]
    Set $T(x,y)=a$ if $\mathrm{pos}_\beta(y)\equiv\mathrm{pos}_\beta(x)+1\pmod m$, and $T(x,y)=b$ otherwise.
\end{itemize}
Then each vertex $u$ has exactly $d_{(a,b)}$ neighbors $v\ne u$ with $(T(u,v),T(v,u))=(a,b)$ for every $a\le b$, and another $d_{(a,b)}$ with joint pair $(b,a)$ when $a<b$. Each key, and each label given its pair's record, uses $O(\log^2 n)$ exact gates (\Cref{rem:boolean}).
\end{lemma}

\begin{proof}
The widths sum to $(m-1)/2$ when $m$ is odd and $q$ when $m$ is even, exactly the number of keys. Thus every key belongs to one range.

\emph{$m$ odd.} The classes $\{c,m-c\}$ for $1\le c\le(m-1)/2$ partition the nonzero differences. For each class, $u$ has the distinct neighbors $u+c$ and $u-c$, giving joint pairs $(a,b)$ and $(b,a)$. A pair with $a<b$ receives $d_{(a,b)}$ classes, and a pair $(a,a)$ receives $d_{(a,a)}/2$, giving the required counts.

\emph{$m$ even.} For $i\in\Z_q$, let
\[
    M_i=\{\{\infty,i\}\}\cup
    \{\{x,y\}:x\ne y\in\Z_q,\ x+y\equiv2i\pmod q\}.
\]
Since $q$ is odd, $2$ has inverse $(q+1)/2$. Every edge therefore lies in exactly one $M_i$, with index $\kappa(x,y)$. Each $M_i$ is a perfect matching: $i$ is paired with $\infty$, and every $x\ne i$ with $2i-x$. This is Walecki's $1$-factorization \cite{Alspach2008Walecki}. A pair $(a,a)$ receives $d_{(a,a)}$ matchings and hence has the required degree.

A pair with $a<b$ receives $d_{(a,b)}$ consecutive pairs of matchings $(M_\beta,M_{\beta+1})$. Each union is a Hamilton cycle ordered by $\mathrm{pos}_\beta$. Indeed, the position map is bijective: $\infty$ goes to $0$, $r=0$ to $1$, positive even $r$ to the even positions, and odd $r$ to the remaining odd positions. The cycle starts with $\{\infty,\beta\}\in M_\beta$ and ends with $\{\beta+1,\infty\}\in M_{\beta+1}$. Between these, consecutive $r$-values sum alternately to $0$ and $2$ modulo $q$, so the edges alternate between the two matchings. Orienting by increasing position gives each vertex one successor of joint type $(a,b)$ and one predecessor of type $(b,a)$. These are distinct since $a<b$ forces $m\ge4$. Summing over the assigned cycles gives the required degrees.

The formulas use a constant number of additions, comparisons, and modular reductions on $O(\log n)$-bit integers.
\end{proof}

\begin{lemma}
\label{lem:profile-correctness}
Assume $\tol < 1/(2n^2)$ and that $c^\star$ is a 1-WL-stable coloring with self-loops folded into initial vertex colors. Then \Cref{alg:profile} outputs, at support $\emptyset$:
\begin{enumerate}
    \item $n_k = |\{v : c^\star(v) = k\}|$ for each $k \in [n]$;
    \item $P = \{\!\{ (c^\star(u), c^\star(v), \bar E(u, v), \bar E(v, u)) : (u, v) \in [n]^2 \}\!\}$ as a sparse (tuple, count) list;
    \item $e_{\mathrm{self}}(k) = \bar E(v, v)$ for any $v \in B_k := \{v : c^\star(v) = k\}$ (well-defined by WL-stability);
    \item $V_{\mathrm{lbl}}(k) = V(v)$ for any $v \in B_k$ (well-defined by WL-stability).
\end{enumerate}
\end{lemma}
 
\begin{proof}
\emph{Block sizes.} For fixed $k$, the aggregate $(1/n) \sum_v \ind{c^\star(v) = k} + \eta$ equals $n_k / n + \eta$, and $\rho(n A_k)$ recovers $n_k$ exactly under $\tol < 1/(2n)$.
 
\emph{Self-loop labels.} WL-stability with self-loops folded into initial colors ensures $\bar E(v, v)$ is constant on each block $B_k$; call this constant $e_{\mathrm{self}}(k)$. Since $\bar E(v,v)\in[n^2]$, we extract $e_{\mathrm{self}}(k)$ bit-by-bit: for each bit $j \in [0,\lceil\log_2(n^2+1)\rceil)$, aggregate $(1/n) \sum_v \ind{c^\star(v) = k} \cdot (j\text{-th bit of } \bar E(v, v))$, which has true value $n_k \cdot (\text{$j$-th bit})/n$, and recover the bit by thresholding at $1/(2n)$.

\emph{Vertex labels.} Since $c^\star$ refines the initial coloring 
$\bar V$ (which encodes $V$), $V$ is constant on each block $B_k$; 
call this constant $V_{\mathrm{lbl}}(k)$. For each bit $j \in [0, d_1)$, 
the aggregate $t^{(j)} = (1/n)\sum_v \ind{c^\star(v) = k} \cdot 
(j\text{-th bit of } V(v)) + \eta$ has true value $n_k \cdot (j\text{-th bit 
of } V_{\mathrm{lbl}}(k))/n$, recovered by the same threshold argument.
 
\emph{Joint edge profile.} \Cref{lem:alg2-correctness} applied to the tuples $z_{u, v} = (c^\star(u), c^\star(v), \bar E(u, v), \bar E(v, u))$ (each of $O(\log n)$ bits) returns $P$ as the lexicographically descending (distinct tuple, count) list. Since each tuple is computable at support $\{u, v\}$ (both colors and both edge directions are accessible there), the preconditions of \Cref{alg:multiset-2} are met.
\end{proof}

\begin{lemma}
\label{lem:biregular}
Let $(\{n_k\}, P)$ be a sparse joint profile arising from a joint-WL-stable coloring of some input graph, and let $\tilde G$ be the graph produced by \Cref{alg:recon}. Then for every entry $((k, k', (a, b)), \mathrm{count}) \in P$:
\begin{enumerate}
    \item every $u \in B_k$ has exactly $\mathrm{count} / n_k$ vertices $v \in B_{k'}$ with $(\tilde E(u, v), \tilde E(v, u)) = (a, b)$;
    \item every $v \in B_{k'}$ has exactly $\mathrm{count} / n_{k'}$ vertices $u \in B_k$ with the same joint pair;
    \item the total number of ordered pairs $(u, v) \in B_k \times B_{k'}$ in $\tilde G$ with joint pair $(a, b)$ is exactly $\mathrm{count}$.
\end{enumerate}
Here $B_k=\{s:K(s)=k\}$ is a block of slots. For $k>k'$, exchange $u,v$ and use the reverse entry $((k',k,(b,a)),\mathrm{count})$, which has the same count.
\end{lemma}

\begin{proof}[Proof of \Cref{lem:biregular}]
\emph{Step 1: count is divisible by $L$.} In the original graph $G$, joint-WL-stability of $c^\star$ implies that for every $u \in B_k$, the number of $v \in B_{k'}$ with joint pair $(\bar E(u, v), \bar E(v, u)) = (a, b)$ is a constant $d^{\mathrm{out}}$ independent of $u$. Hence $\mathrm{count} = n_k \cdot d^{\mathrm{out}}$, so $n_k \mid \mathrm{count}$. Symmetrically $n_{k'} \mid \mathrm{count}$. Therefore $L = \mathrm{lcm}(n_k, n_{k'}) = n_k n_{k'} / \gcd(n_k, n_{k'})$ divides $\mathrm{count}$, and $r := \mathrm{count} / L$ is a nonnegative integer.
 
\emph{Step 2: layer structure.} For $k < k'$, let $g = \gcd(n_k, n_{k'})$. Define, for $s \in [0, g)$,
\[
    \Lambda_s := \{(u, v) \in B_k \times B_{k'} : (\mathrm{idx}(v) - \mathrm{idx}(u)) \bmod g = s\}.
\]
These $\{\Lambda_s\}_{s=0}^{g-1}$ partition $B_k \times B_{k'}$. For fixed $u$, the number of $v \in B_{k'}$ with $\mathrm{idx}(v) \equiv \mathrm{idx}(u) + s \pmod g$ is $n_{k'} / g$ (since $g \mid n_{k'}$, the congruence class has exactly $n_{k'}/g$ members in $[0, n_{k'})$). Hence every $u \in B_k$ has exactly $n_{k'}/g$ outgoing edges into $\Lambda_s$. Similarly every $v \in B_{k'}$ has $n_k/g$ incoming edges from $\Lambda_s$. Each layer has $n_k \cdot n_{k'}/g = L$ pairs.
 
\emph{Step 3: joint-label assignment.} The widths $r_e=\mathrm{count}_e/L$ in the $(k,k')$ group sum to $g$, so their ranges partition $[0,g)$. For $u\in B_k$ and $v\in B_{k'}$, the queries $(u,v)$ and $(v,u)$ use the same shift $s=(\mathrm{idx}(v)-\mathrm{idx}(u))\bmod g$ and find the same record, returning its first and second labels respectively. Thus the entry $(a,b)$ assigns joint pair $(a,b)$ to exactly $r=\mathrm{count}/L$ layers.

For (1), every $u \in B_k$ has $r \cdot (n_{k'}/g) = \mathrm{count}/n_k$ vertices $v \in B_{k'}$ with joint pair $(a, b)$. For (2), the analogous incoming count for $v \in B_{k'}$ is $r \cdot (n_k/g) = \mathrm{count}/n_{k'}$. For (3), the total over $B_k \times B_{k'}$ is $r \cdot L = \mathrm{count}$.
 
\emph{Step 4: diagonal case when $k = k'$.} The profile includes $n_k$ self-loop pairs of label $(e_{\mathrm{self}}(k),e_{\mathrm{self}}(k))$. Set $\mathrm{count}^{\ne}_{(a,b)} = \mathrm{count}_{(a,b)} - n_k\ind{a=b=e_{\mathrm{self}}(k)}$ and $d_{(a,b)} = \mathrm{count}^{\ne}_{(a,b)}/n_k$. These are the off-diagonal per-vertex degrees. Reversal of ordered pairs gives equal counts for $(a,b)$ and $(b,a)$, so the representative degrees satisfy $\sum_a d_{(a,a)}+2\sum_{a<b}d_{(a,b)}=n_k-1$. For $(a,a)$, the off-diagonal count is twice the number of unordered $a$-edges and is therefore even, so $d_{(a,a)}$ is even when $n_k$ is odd. Thus \Cref{lem:block-realize} applies. The resulting table realizes the off-diagonal counts and places the designated self-loop label at each diagonal position. Including this one self-loop per vertex restores $\mathrm{count}_{(a,b)}/n_k$ vertices of each joint type, proving parts (1)--(3).
\end{proof}

\begin{nonlemma}[\ref{lem:wl-preservation}, restated]
Let $G$ be an arity-2 input with 1-WL-stable coloring $c^\star$ and associated profile $(\{n_k\}, P)$. Let $\tilde G$ be the reconstruction produced by \Cref{alg:recon} on $(\{n_k\}, P)$, labeled as in \Cref{alg:result2}. Then $G \sim_{\WL} \tilde G$.
\end{nonlemma}

\begin{proof}[Proof of \Cref{lem:wl-preservation}]

Let $B_k=\{v:c^\star(v)=k\}$ in $G$ and $\tilde B_k=\{s:K(s)=k\}$ in $\tilde G$. Both have size $n_k$, and corresponding blocks have the same vertex and self-loop labels by \Cref{lem:profile-correctness} and the unfolding step of \Cref{alg:result2}. Stability of $c^\star$ gives a common number of neighbors in $B_{k'}$ of each joint label type $(a,b)$ for every vertex in $B_k$. By \Cref{lem:biregular,lem:block-realize}, the reconstruction has exactly these same counts, subtracting the self-loop when $k=k'$. Thus the two block partitions are equitable with identical parameters.

Run joint $\WL$ on the disjoint union of $G$ and $\tilde G$. Inductively, every vertex in $B_k\cup\tilde B_k$ has the same color. This holds initially because their labels agree. If it holds at round $r$, each color is a function $\chi_r(k)$ of the block, and the next signature depends only on $\chi_r(k)$ and the common neighbor counts. The claim therefore holds at round $r+1$. Since corresponding blocks have equal sizes, every stable color occurs equally often in $G$ and $\tilde G$, proving $G\sim_\WL\tilde G$. This is the equitable-partition characterization of color refinement \cite{RAMANA1994247}, applied to joint edge labels.

\end{proof}

\begin{lemma}
\label{lem:compilation-size}
Assume $\tol<1/(2n^2)$. The compilation circuit of \Cref{alg:result2} has parameter size $C_h+\tilde O(n^2d_2+nd_1)$, where $C_h$ is the size of the source neural network $h$.
\end{lemma}

\begin{proof}
We count each stage, absorbing the $O(\log n)$ cost of integer extraction (\Cref{rem:rounding}) into $\tilde O$.

\emph{\Cref{alg:canon}.} Extracting $L_E$ costs $\tilde O(n^2d_2)$ orbits, and comparisons against it cost $O(n^2d_2)$ at support $\{u,v\}$. Extracting $L_W$ and looking up each vertex label cost $\tilde O(nd_1)$ more orbits. The total is $\tilde O(n^2d_2+nd_1)$.

\emph{\Cref{alg:wl}.} In each round, \Cref{alg:signature} has $n-1$ outer iterations, each with $O(\log n)$ bit operations and count extraction, using $O(n\log n)$ orbits. \Cref{alg:rank} compares $O(n\log n)$-bit signatures at support $\{u,v\}$ and extracts the rank in $O(\log n)$ more orbits. Thus each round costs $\tilde O(n)$ and all $n$ rounds cost $\tilde O(n^2)$.

\emph{\Cref{alg:profile}.} Block sizes cost $\tilde O(n)$ orbits, self-loop labels $O(n\log n)$, and vertex labels $O(nd_1)$. Extracting the joint profile on $O(\log n)$-bit tuples costs $\tilde O(n^2)$, for a total of $\tilde O(n^2+nd_1)$.

\emph{\Cref{alg:recon}.} All gates have support $\emptyset$, so gate and parameter size agree. Phase 1 uses $O(n\log n)$ gates for prefix sums and $O(n^2\log n)$ to compare slots with block starts. Phase 2 processes at most $n^2$ records, using $O(\log^2 n)$ gates per record for $\gcd$ and division (\Cref{rem:boolean}). Since $P$ groups equal $(k,k')$ entries consecutively, their prefix sums cost $O(\log n)$ gates per record.

Phase 3 has $n^2$ queries, each requiring $O(\log^2 n)$ gates for its key and label (\Cref{lem:block-realize}). The lookup sorts $N\le2n^2$ records and queries, each of $O(\log n)$ bits. Batcher's network \cite{10.1145/1468075.1468121} uses $O(N\log^2 N)$ comparators of $O(\log n)$ gates each. The scan costs $O(N\log n)$ gates, followed by a second sort. Width-$0$ records receive keys above every query. Each queried group has a positive-width record starting at $0$, and its ranges partition the possible keys, so the scan returns the correct record. The total is $O(n^2\log^3 n)=\tilde O(n^2)$.

The indexed reads of $n_k$, $\mathrm{start}[k]$, $e_{\rm self}(k)$, and slot data use the same sort-and-scan lookup: sort table records and queries by index, copy the table value to each matching query, then restore query order. A constant number of batches of $O(n^2)$ records of $O(\log n)$ bits costs $O(n^2\log^3 n)$ gates in total. Thus these reads are included in the reconstruction bound.

\emph{Unfolding.} For each slot $s$, testing $c^\star(v)=K(s)$ costs $O(\log n)$ support-$\{v\}$ orbits. Each vertex-label bit then uses $O(1)$ orbits for masking, aggregation, and thresholding, giving $\tilde O(nd_1)$ in total. Likewise, for each slot pair $(s,t)$, testing $\bar E(u,v)=\tilde E(s,t)$ costs $O(\log n)$ support-$\{u,v\}$ orbits, and each edge-label bit costs $O(1)$ more. This gives $\tilde O(n^2d_2)$, including diagonal and off-diagonal input pairs.

\emph{Replicated $h$.} Replicating $h$ at support $\emptyset$ adds at most $C_h$ orbits.

The total is $C_h+\tilde O(n^2d_2+nd_1)$.
\end{proof}

\begin{nontheorem}[\ref{thm:result2}, restated]
\label{thm:result2-restated}
Let $U_2$ be the class of $1$-WL-invariant symmetric functions on arity-$2$ boolean input. For every neural network $h$ of size $C_h$ that computes $f \in U_2$, and every $\tol < 1/(2n^2)$, there is an $\SC_2^\tol$ circuit of parameter size $C_h + \tilde O(n^2 d_2 + n d_1)$ that computes $f$ exactly on the boolean domain using the same computation gates as $h$.
\end{nontheorem}
 
\begin{proof}
Build the circuit via \Cref{alg:result2}.
 
\emph{Correctness.} Let $G = (V, E)$ be the input. The compiled circuit implements the following composition:
\begin{itemize}
    \item \Cref{lem:canon-correctness}: \Cref{alg:canon} produces canonical integer indices $(\bar V, \bar E)$ together with lookup lists $L_W, L_E$ at support $\emptyset$.
    \item \Cref{lem:wl-matches-standard}: $c^\star$ is the combined-1-WL-stable coloring of $(\bar V, \bar E)$.
    \item \Cref{lem:profile-correctness}: the profile $(\{n_k\}, P, \{e_{\mathrm{self}}(k)\}, \{V_{\rm lbl}(k)\})$ records the true block sizes, edge-triple multiset, per-block self-loop labels, and per-block vertex labels of $(\bar V, \bar E)$ under $c^\star$.
    \item \Cref{lem:biregular,lem:block-realize}: the slot graph $(K, \tilde E)$ realizes the profile.
\end{itemize}

The unfolding step recovers the original bitstring labels. For slot $s$, the vertices with $c^\star(v)=K(s)$ form a nonempty block with common label $V_{\rm lbl}(K(s))$. For slot pair $(s,t)$, the pairs with $\bar E(u,v)=\tilde E(s,t)$ form a nonempty set with a common edge label (\Cref{lem:canon-correctness}). In each case, aggregating a label bit gives either $0$ or at least $1/n$ for vertices and $1/n^2$ for edges. Under $\tol<1/(2n^2)$, thresholding recovers every bit exactly. Call the resulting graph $\tilde G$. By \Cref{lem:wl-preservation}, $\tilde G\sim_\WL G$ in the original labeling.
 
The replicated $h$ at support $\emptyset$ evaluates $h(\tilde G)$. Since $h$ computes $f$, this equals $f(\tilde G)$. Since $f$ is $1$-WL-invariant, $f(\tilde G) = f(G)$. Therefore the compiled output equals $f(G)$.
 
\emph{Parameter size.} By \Cref{lem:compilation-size}, $C_h + \tilde O(n^2 d_2 + n d_1)$.
 
\emph{Accuracy.} Under $\tol < 1/(2n^2)$, the discrete aggregates are rounded after their stated rescalings, which bound the rescaled error by less than $1/2$. The reconstruction and unfolding operate on the recovered integer state. The source network is then evaluated using its original computation gates at support $\emptyset$, so compilation introduces no additional error on the boolean domain.
\end{proof}

\begin{corollary}
\label{cor:classical-sc}
Let a WL-invariant boolean function $f$ be computed by a boolean circuit $h$ of size $C_h$ over bounded-fan-in boolean gates and unbounded-fan-in threshold gates. Then the classical symmetric circuit model of Anderson \& Dawar \cite{anderson2014symmetriccircuitsfixedpointlogics}, with the same basis and no noise, computes $f$ with parameter size $C_h+\tilde O(n^4+n^2d_2+nd_1)$.
\end{corollary}
 
\begin{proof}[Proof sketch]
Replicate the boolean source circuit $h$ gate for gate at support $\emptyset$. The reconstruction arithmetic uses the boolean subcircuits of \Cref{rem:boolean}. Each noisy-sum followed by $\rho$ in the extraction is replaced in one of two ways:
 
\emph{(i) Threshold-one aggregates.} The output is $\ind{k \ge 1}$ for a boolean-indicator sum $k$; in the classical model this is replaced by a single threshold gate $\mathrm{TH}_1$. All per-bit aggregates in \Cref{alg:multiset-extraction,alg:multiset-2,alg:signature}, the bit-by-bit self-loop extraction in \Cref{alg:profile}, the unfolding aggregates of \Cref{alg:result2} are of this form. The lexicographic comparisons themselves use bounded-fan-in boolean gates.
 
\emph{(ii) Full-integer aggregates.} The output is the integer $k \in [0, r]$ itself for a boolean-indicator sum of $r$ terms. The $j$-th bit of $k$ is $\bigoplus_{i \ge 1} \mathrm{TH}_{i \cdot 2^j}(\text{inputs})$, requiring $\lfloor r/2^j\rfloor$ thresholds per bit and $O(r)$ gates across all bits, including bounded-fan-in XOR trees. These arise from the $\mathrm{count}$ aggregates in \Cref{alg:multiset-extraction} ($r = n$), \Cref{alg:multiset-2} ($r = n^2$), and \Cref{alg:signature} ($r = n$); the rank aggregate in \Cref{alg:rank} ($r = n$); and the block-size aggregate in \Cref{alg:profile} ($r = n$).

Summing the threshold-gate counts orbit-by-orbit:
\begin{itemize}
    \item \Cref{alg:multiset-extraction}: $O(n d_1)$ from regime (i) + $O(n^2)$ from regime (ii).
    \item \Cref{alg:multiset-2} (called twice: once on $E$ in \Cref{alg:canon}, once on color-triples in \Cref{alg:profile}): $O(n^2 d_2)$ from regime (i) + $O(n^4)$ from regime (ii).
    \item \Cref{alg:wl} across $n$ rounds: $O(n^2 \log n)$ from (i) + $O(n^3)$ from (ii)
(dominated by $O(n)$ rank extractions per round).
    \item \Cref{alg:profile} self-loop labels: $O(n \log n)$ from (i).
    \item \Cref{alg:recon}: $\tilde O(n^2)$ boolean gates at support $\emptyset$. Unfolding contributes $\tilde O(n^2d_2+nd_1)$ gates from regime (i).
\end{itemize}
This sums to $C_h + \tilde O(n^4 + n^2 d_2 + n d_1)$. The $n^4$ term comes from the full-integer count extractions in \Cref{alg:multiset-2}, which dominate whenever $d_2 = o(n^2)$.
 
The symmetry action, support structure, and correctness arguments are unchanged by these local replacements. No noise tolerance is needed in the classical model; the $\tol < 1/(2n^2)$ assumption is vacuous there.
\end{proof}

\section{Combinatorial barrier for $\SC_3^\tol$}
\label{app:result3}

We formalize the barrier to extending \Cref{thm:result2} to $\SC_3^\tol$ 
via the 2-WL profile reconstruction strategy.

\paragraph{The reconstruction strategy.} The proof of \Cref{thm:result2} 
follows a natural template: canonicalize labels, run $k$-WL to its 
fixed point, extract the resulting profile to support $\emptyset$, and 
reconstruct a $k$-WL-equivalent graph. For a WL-invariant target $f^*$, 
the reconstructed graph has the same value of $f^*$ as the input, so a 
replicated NN evaluating $f^*$ on the reconstruction yields a correct 
$\SC_k^\tol$ compilation. The key enabling step is reconstruction: from 
the $k$-WL profile, produce a graph with that profile.

For $k = 1$ (\Cref{lem:wl-preservation}), reconstruction is always 
possible via the biregular construction of \Cref{alg:recon}. For $k = 2$, 
the analog would require: given a valid $2$-WL profile, produce a graph 
realizing it.

\begin{proposition}[Conway-99 barrier]
\label{prop:conway-barrier}
A uniform polynomial-time algorithm that, on input a $2$-WL profile, 
outputs a graph realizing that profile (when one exists) would resolve 
the existence of a strongly regular graph with parameters 
$\mathrm{srg}(99, 14, 1, 2)$, a known open problem in combinatorics \cite{conway99}.
\end{proposition}

\begin{proof}
A strongly regular graph $\mathrm{srg}(v, k, \lambda, \mu)$ has 
$v$ vertices, is $k$-regular, and every pair of adjacent (resp.\ 
non-adjacent) vertices has exactly $\lambda$ (resp.\ $\mu$) common 
neighbors. The $2$-WL profile of any strongly regular graph is 
determined entirely by its parameters $(v, k, \lambda, \mu)$: the 
multiset of $2$-WL colors on pairs $(u, v)$ depends only on the 
adjacency type (equal, adjacent, non-adjacent) and the combinatorial 
counts above.

For $(v, k, \lambda, \mu) = (99, 14, 1, 2)$, call this profile $\Pi$. 
An $\mathrm{srg}(99, 14, 1, 2)$ exists iff some graph realizes $\Pi$. 
A uniform polynomial-time $2$-WL profile realization algorithm applied 
to $\Pi$ would therefore produce an $\mathrm{srg}(99, 14, 1, 2)$ if 
one exists, and fail otherwise, resolving the question (as a candidate can be checked directly).
\end{proof}

\begin{remark}
\Cref{prop:conway-barrier} makes uniform reconstruction-based 
$\SC_3^\tol$ compilation seem unlikely, but does \emph{not} rule out $\SC_3^\tol$ 
compilation in general. A non-reconstructive compilation transforming the NN's computation into a function of the $2$-WL profile 
without materializing a representative graph could in principle 
exist. Whether such a compilation is achievable is an open problem.
\end{remark}

\section{Proof of Theorem~\ref{thm:result4}}
\label{app:result4}

We prove the transfer separately for the PAC, agnostic PAC, and SQ 
settings. In all three, the key observation is that our compilation 
(\Cref{alg:result2}) is a deterministic post-processing of a hypothesis; 
it is independent of the training data, the learning algorithm, and the 
distribution.

\subsection{Setup}

Fix a 1-WL-invariant target $f^* : \mathcal{G}_n \to \R$ and a class 
$\mathcal{H}$ of neural networks on arity-2 graph input (presented as a 
flattened bit-vector of length $n^2 d_2 + n d_1$). Let $\mathrm{compile} 
: \mathcal{H} \to \SC_2^\tol$ denote the compilation map of 
\Cref{alg:result2}; by \Cref{thm:result2}, $\mathrm{compile}(h)$ 
has parameter size $|h| + \tilde O(n^2 d_2 + n d_1)$. By Corollary~\ref{cor:lossless}, 
for any input $G$,
\[
  |\mathrm{compile}(h)(G) - f^*(G)| \;\le\; \sup_{G' \sim_\WL G} |h(G') - f^*(G')|.
\]

We will also use a stronger consequence, specific to WL-invariant 
targets: the reconstruction $\mathrm{Recon} : \mathcal{G}_n \to \mathcal{G}_n$ 
produced internally by \Cref{alg:result2} satisfies (i) $\mathrm{Recon}(G) 
\sim_\WL G$, (ii) $\mathrm{compile}(h)(G) = h(\mathrm{Recon}(G))$, 
and (iii) $f^*(\mathrm{Recon}(G)) = f^*(G)$ by 1-WL-invariance.

\begin{remark}[What compactness provides]
\label{rem:compactness}
Data independence of $\mathrm{Recon}$ preserves the sample and query guarantees. Its uniform support-$2$ implementation also gives hypotheses in $\SC_2^\tol$ of size $|h|+g$, where $g=\tilde O(n^2d_2+nd_1)$, with polynomial-time preprocessing and compilation. The quantitative bound transfers parameter lower bounds: if a WL-invariant target requires at least $B$ parameters in $\SC_2^\tol$, then every source neural network computing it has size at least $B-g$.
\end{remark}

\subsection{PAC transfer (realizable setting)}

\begin{proposition}[PAC transfer]
\label{prop:pac-transfer}
Suppose $\mathcal A$ is a distribution-free realizable PAC learner for $\mathcal H$ \cite{valiant1984}. For every distribution $D$ and 1-WL-invariant target $f^*\in\mathcal H$, it takes $m=s(\epsilon,\delta)$ i.i.d.\ samples and returns $h$ with
\[
    \Pr_{G\sim D}[h(G)\ne f^*(G)]\le\epsilon
\]
with probability at least $1-\delta$, in time $\poly(m,1/\epsilon,1/\delta,|h|)$.

Define $\mathcal A'$ by applying $\mathrm{Recon}$ to each sample, running $\mathcal A$ on $(\mathrm{Recon}(G_i),y_i)_{i\le m}$, and compiling the returned $h$. Then $\mathcal A'$ learns $f^*$ with the same sample complexity, hypotheses in $\{\mathrm{compile}(h):h\in\mathcal H\}\subseteq\SC_2^\tol$, parameter size $|h|+\tilde O(n^2d_2+nd_1)$, and runtime overhead $\poly(m,n,d_1,d_2)$.
\end{proposition}

\begin{proof}
On input samples $(G_i, f^*(G_i))$, the learner $\mathcal{A}'$ first 
preprocesses each example to $(\mathrm{Recon}(G_i), f^*(G_i))$ and then 
runs $\mathcal{A}$ to obtain $h$. Output $\mathrm{compile}(h) \in 
\SC_2^\tol$. The sample complexity is $s(\epsilon, \delta)$ by 
construction.

Preprocessing is a deterministic transformation $G_i \mapsto 
\mathrm{Recon}(G_i)$, so the preprocessed samples are i.i.d.\ from 
$\mathrm{Recon}_* D$, with labels $f^*(G_i) = f^*(\mathrm{Recon}(G_i))$ 
by $1$-WL-invariance. Since $\mathcal{A}$ is distribution-free, its 
realizable PAC guarantee applies on $\mathrm{Recon}_* D$: with probability 
$\ge 1 - \delta$,
\[
    \Pr_{\bar G \sim \mathrm{Recon}_* D}[h(\bar G) \ne f^*(\bar G)] \le \epsilon.
\]
Equivalently, $\Pr_{G \sim D}[h(\mathrm{Recon}(G)) \ne f^*(\mathrm{Recon}(G))] 
\le \epsilon$. By Corollary~\ref{cor:lossless} and $1$-WL-invariance of $f^*$,
\[
    \mathrm{compile}(h)(G) = h(\mathrm{Recon}(G)), \quad f^*(G) = f^*(\mathrm{Recon}(G)),
\]
so $\Pr_D[\mathrm{compile}(h)(G) \ne f^*(G)] \le \epsilon$. The 
compilation step adds $\poly(n, d_1, d_2)$ runtime.
\end{proof}

\subsection{Agnostic PAC transfer}

\begin{proposition}[Improper agnostic PAC transfer via preprocessing]
\label{prop:agnostic-pac-transfer}
Suppose $\mathcal{A}$ is a distribution-free agnostic PAC learner for 
$\mathcal{H}$ in the sense of \cite{Kearns1994, Haussler}: for 
every distribution $\bar D$ over $\mathcal{G}_n \times \R$, given $m =$
$s(\epsilon, \delta)$ i.i.d.\ samples from $\bar D$, $\mathcal{A}$ outputs 
$h \in \mathcal{H}$ with $\E_{\bar D}[\ell(h(G), y)] \le \inf_{h' \in 
\mathcal{H}} \E_{\bar D}[\ell(h'(G), y)] + \epsilon$ with probability 
$\ge 1 - \delta$, in time $\poly(m, 1/\epsilon, 1/\delta)$.

Then $\mathcal{A}'$ defined by preprocessing $(G_i, y_i) \mapsto 
(\mathrm{Recon}(G_i), y_i)$ followed by $\mathcal{A}$ and then compilation 
is an improper agnostic PAC learner for any 1-WL-invariant target $f^*$, 
with hypotheses in $\SC_2^\tol$. Explicitly, for every distribution $D$ 
over $\mathcal{G}_n$ with $y_i = f^*(G_i)$(with no assumption that $f^*\in\mathcal H$):
\[
    \E_{G \sim D}[\ell(\mathrm{compile}(h)(G), f^*(G))] \;\le\; 
    \inf_{h' \in \mathcal{H}} \E_{G \sim D}[\ell(h'(\mathrm{Recon}(G)), f^*(G))] + \epsilon.
\]
Sample complexity $s(\epsilon, \delta)$, hypothesis parameter size 
$|h| + \tilde O(n^2 d_2 + n d_1)$, runtime overhead $\poly(n, d_1, d_2)$.
\end{proposition}

\begin{proof}
Let $\bar D$ be the distribution of $(\mathrm{Recon}(G), f^*(G))$ for 
$G \sim D$. Since $f^*(\mathrm{Recon}(G)) = f^*(G)$ (1-WL-invariance), 
$\bar D$ is also the distribution of $(\mathrm{Recon}(G), f^*(\mathrm{Recon}(G)))$. 
By $\mathcal{A}$'s distribution-free agnostic guarantee applied to $\bar D$, 
the output $h$ satisfies with probability $\ge 1 - \delta$:
\[
    \E_{\bar G \sim \mathrm{Recon}_* D}[\ell(h(\bar G), f^*(\bar G))] \;\le\; 
    \inf_{h' \in \mathcal{H}} \E_{\bar G \sim \mathrm{Recon}_* D}[\ell(h'(\bar G), f^*(\bar G))] + \epsilon.
\]
Rewriting in terms of $D$ via the substitution $\bar G = \mathrm{Recon}(G)$, 
and using $\mathrm{compile}(h)(G) = h(\mathrm{Recon}(G))$ 
(Corollary~\ref{cor:lossless}), yields the stated bound.

The comparison class is $\mathcal H\circ\mathrm{Recon}:=\{h'\circ\mathrm{Recon}:h'\in\mathcal H\}$.
\end{proof}

\begin{remark}
The setup of \Cref{prop:agnostic-pac-transfer} is improper: 
$\mathrm{compile}(h) \in \SC_2^\tol$ may not be in $\mathcal{H}$ even if 
$h \in \mathcal{H}$, and vice-versa.

The class $\mathcal H\circ\mathrm{Recon}$ consists of 1-WL-invariant functions, but need not be contained in $\mathcal H$. Its best risk can be larger, since $h'$ may perform worse on the reconstructed representative than on $G$. For any 1-WL-invariant $h'\in\mathcal H$, however, $h'\circ\mathrm{Recon}=h'$. Thus the benchmark is at least as good as the best invariant member of $\mathcal H$.
\end{remark}

\subsection{SQ transfer}

\begin{proposition}[SQ transfer]
\label{prop:sq-transfer}
Suppose $\mathcal A$ is an SQ learner for $\mathcal H$ \cite{kearns1993}: for every distribution $D$ and target $f^*\in\mathcal H$, it uses $q(\epsilon,\delta)$ queries at tolerance $\tau_{\rm SQ}(\epsilon,\delta)$ and returns $h$ with $\Pr_D[h\ne f^*]\le\epsilon$ with probability at least $1-\delta$. Its oracle $\mathrm{STAT}_D(\phi,\tau_{\rm SQ})$ returns $\E_D[\phi(G,f^*(G))]\pm\tau_{\rm SQ}$ for $\phi:\mathcal G_n\times\R\to[-1,1]$.

For a 1-WL-invariant $f^*\in\mathcal H$, define $\mathcal A'$ by running $\mathcal A$, replacing each query $\phi$ by $\phi\circ(\mathrm{Recon},\mathrm{id})$, and compiling the returned $h$. Then $\mathcal A'$ learns $f^*$ with the same query complexity and tolerance, with hypotheses in $\SC_2^\tol$ of parameter size $|h|+\tilde O(n^2d_2+nd_1)$.
\end{proposition}

\begin{proof}
The transformed query still takes values in $[-1,1]$. Since $f^*(\mathrm{Recon}(G))=f^*(G)$,
\[
    \E_D[\phi(\mathrm{Recon}(G),f^*(G))]
    =\E_{\mathrm{Recon}_*D}[\phi(G,f^*(G))].
\]
Thus the oracle answers simulate $\mathcal A$ on $\mathrm{Recon}_*D$ at the same tolerance. Its guarantee gives $\Pr_{\mathrm{Recon}_*D}[h\ne f^*]\le\epsilon$. Using Corollary~\ref{cor:lossless},
\[
    \Pr_D[\mathrm{compile}(h)\ne f^*]
    =\Pr_{\mathrm{Recon}_*D}[h\ne f^*]\le\epsilon.
\]
\end{proof}

Combining \Cref{prop:pac-transfer,prop:agnostic-pac-transfer,prop:sq-transfer} 
proves \Cref{thm:result4}.

\section{Proofs of Hardness below Parameter Threshold}
\label{app:result5}

\subsection{Communication Complexity Lemmas}

Throughout this appendix, $n$ is even. The $\SC_2$ upper bounds require $\tol<1/(2n^2)$. The $\SC_1$ lower bounds hold for $\tol\le1/2$, with denominator $\log(1/\tol)$, which is $O(\log n)$ when $\tol\ge n^{-c}$.
We write $\DISJ_N : \{0,1\}^N \times \{0,1\}^N \to \{0,1\}$ for set
disjointness: $\DISJ_N(u, v) = 1$ iff $\langle u, v \rangle = 0$.
Kalyanasundaram and Schnitger's theorem gives
$\mathrm{CC}(\DISJ_N) = \Omega(N)$ in the deterministic two-party model
\cite{KalyanasundaramSchnitger}.

\begin{nonlemma}[\ref{lem:sc1-simulation}, restated]
Let $C$ be an $\SC_1^\tol$ circuit with parameter size $P$ and $\tol \le 1/2$, and fix
any partition $[n] = A \sqcup B$. Then $C$ can be simulated by a
deterministic $2$-party protocol where Alice holds $\{x_i : i \in A\}$,
Bob holds $\{x_i : i \in B\}$, and the total communication is
$O(P \log(1/\tol))$ bits.
\end{nonlemma}

\begin{proof}
For $n\le2$, exchanging the input bits read by $C$ costs $O(P)$ bits. Assume $n>2$. Each singleton-support orbit has one gate $h_i$ at each support $\{i\}$, by \Cref{rem:support-convention}. Alice maintains these values for $i\in A$, Bob for $i\in B$, and both maintain support-$\emptyset$ values. Process gate orbits in topological order. Exact computation gates are local: a permutation fixing such a gate fixes every ordered input position, so each input's minimum support is contained in the gate's support.

Consider an aggregation orbit with support $\{j\}$ and fan-in $r$. For each singleton input orbit $(h_i)_i$, let $\alpha_h,\beta_h\in\{0,1\}$ indicate whether the aggregation reads $h_j$ and all $h_i$ with $i\ne j$, respectively. These are the two $\Fix(j)$-orbits, so they describe every possible input set. Put $m=\sum_h\beta_h$. If $m>0$, define
\[
    z_i=\frac1m\sum_{h:\beta_h=1}h_i,\qquad
    \mu=\frac1n\sum_i z_i.
\]
Each $z_i\in[-1,1]$ is locally computable by the party owning $i$. Writing $b$ for the sum of the support-$\emptyset$ inputs, the true aggregation value at $j$ is
\[
    \frac1r\left(b+\sum_h(\alpha_h-\beta_h)h_j+nm\mu\right).
\]
All terms except $\mu$ are available to the owner of $j$, and $r\ge(n-1)m$. Each party sends its partial mean $n^{-1}\sum_{i\in A}z_i$ or $n^{-1}\sum_{i\in B}z_i$ to absolute error at most $\tol/8$. Both partial means lie in $[-1,1]$, so this costs $O(\log(1/\tol))$ bits and gives a common $\widehat\mu$ with $|\widehat\mu-\mu|\le\tol/4$. Substitution changes every aggregation in the orbit by at most
\[
    \frac{nm}{r}\frac\tol4
    \le\frac{n}{n-1}\frac\tol4
    \le\frac\tol2.
\]
Thus all computed values belong to one admissible noise realization. If $m=0$, the entire aggregation is local.

A support-$\emptyset$ aggregation reads whole singleton orbits and support-$\emptyset$ gates. Combine its singleton inputs into $z_i$ in the same way; now $r\ge nm$, so the same communication gives error at most $\tol/4$. Both parties can compute the resulting common value. This charges one exchange per aggregation orbit, regardless of how many input orbits it reads. There are at most $P$ such orbits, giving $O(P\log(1/\tol))$ bits in total.
\end{proof}

\subsection{Collision detection}
\label{sec:f2}
 
Define $f_2 : \{0,1\}^{n \times d_1} \to \{0,1\}$ by
\[
f_2(X) := \ind{\exists\, i \ne j : x_i = x_j}.
\]
 
\begin{proposition}[SC$_2$ upper bound]
\label{prop:f2-sc2}
For all $d_1 \ge 1$ and $\tol < 1/(2n^2)$, $f_2 \in \SC_2^\tol$ with $O(d_1)$
parameters (and $O(n^2 d_1)$ total gates).
\end{proposition}
 
\begin{proof}
At each support $\{i, j\}$ with $i \ne j$, the indicator $\ind{x_i = x_j}$ is a $d_1$-way AND of bit-equality checks. Aggregating these indicators over $i \ne j$ and thresholding at $1/(2n(n-1))$ gives a circuit of $O(d_1)$ parameters.
\end{proof}
 
\begin{proposition}[SC$_1$ lower bound for $f_2$]
\label{prop:f2-sc1}
Suppose $d_1 \ge \lceil \log_2 n \rceil + 2$. Any $\SC_1^\tol$ circuit
computing $f_2$ has parameter size $\Omega(n/\log(1/\tol))$, and hence $\Omega(n/\log n)$ when $\tol\ge n^{-c}$.
\end{proposition}
 
\begin{proof}
We reduce the two-party disjointness problem $\DISJ_{n/2}$ to $f_2$:
we show that if $C$ is an $\SC_1^\tol$ circuit computing $f_2$ with
parameter size $P$, then $C$ can be used to decide $\DISJ_{n/2}$ with
$O(P \log(1/\tol))$ bits of communication. Kalyanasundaram--Schnitger's
$\Omega(n/2)$ lower bound for $\DISJ_{n/2}$ then forces
$P = \Omega(n / \log(1/\tol))$.
 
Set $N := n/2$. Alice holds $u \in \{0,1\}^N$, Bob holds
$v \in \{0,1\}^N$, and they wish to decide whether
$\langle u, v \rangle = 0$.
 
\emph{Encoding DISJ as a collision problem.}  We will build a size-$n$
multiset $X(u,v)$ of $d_1$-bit strings so that $f_2(X(u,v)) = 1$ iff
$u$ and $v$ are \emph{not} disjoint. For each DISJ
coordinate $c \in [N]$, we reserve a distinct target string
$\iota(c) \in \{0,1\}^{d_1}$. Alice requests coordinate
$c$ by placing $\iota(c)$ in the multiset, but only if $u_c = 1$; she
places a harmless filler string otherwise. Bob does the same using
his $v$. A collision in the multiset can only occur when both Alice
and Bob chose the same coordinate~$c$, i.e., when $u_c = v_c = 1$.
 
Concretely, since $2^{d_1} \ge 4n \ge 3N$, we can choose three
pairwise disjoint families of $N$ distinct strings in $\{0,1\}^{d_1}$:
\begin{itemize}
    \item target strings $\iota(1), \ldots, \iota(N)$,
    \item Alice's fillers $\pi_A(1), \ldots, \pi_A(N)$,
    \item Bob's fillers $\pi_B(1), \ldots, \pi_B(N)$.
\end{itemize}
All $3N$ strings are distinct.
 
\emph{Construction of $X(u,v)$.}  For each $c \in [N]$:
\begin{itemize}
    \item Alice contributes $\iota(c)$ if $u_c = 1$; otherwise $\pi_A(c)$.
    \item Bob contributes $\iota(c)$ if $v_c = 1$; otherwise $\pi_B(c)$.
\end{itemize}
Let $X(u,v)$ be the resulting multiset of $2N = n$ strings.
 
\emph{Correctness of the reduction.}  Any two fillers are distinct. Any filler
is distinct from every target. So the only
possible collision in $X(u,v)$ is between Alice's $\iota(c)$ and
Bob's $\iota(c)$ for some $c$; and this pair appears iff
$u_c = v_c = 1$. Therefore
\[
f_2(X(u,v)) = 1 \iff \exists c : u_c = v_c = 1 \iff \lnot \DISJ_N(u,v).
\]
 
Alice and Bob now wish to evaluate
$f_2(X(u,v))$ using the $\SC_1^\tol$ circuit $C$. Each party
constructs their half of $X(u,v)$ locally, partitioning $[n]$ into
Alice's and Bob's indices. By the simulation lemma
(\Cref{lem:sc1-simulation}), they can run $C$ on $X(u,v)$ exchanging
$O(P \log(1/\tol))$ bits total, and learn the output $f_2(X(u,v))$, which
equals $\lnot \DISJ_N(u, v)$.
 
Any deterministic protocol computing $\DISJ_N$ requires
$\Omega(N) = \Omega(n)$ bits of communication, so
$O(P \log(1/\tol)) \ge \Omega(n)$, giving $P = \Omega(n/\log(1/\tol))$.
\end{proof}

\subsection{Tight Lower Bound}
\label{sec:f-struct}

The bound $\Omega(n / \log n)$ of \Cref{prop:f2-sc1} is a factor
$d_1 \log n$ below \Cref{thm:result1}'s $\tilde O(n d_1)$ upper bound. The gap
reflects that $f_2$ uses only $O(\log n)$ bits of each element's
alphabet to encode a DISJ coordinate; the remaining $d_1 - O(\log n)$
bits are unused. Instead, by inserting $\Theta(d_1)$ DISJ coordinates into each element, we close this gap.
 
Fix $d_1 \ge 2 \lceil \log_2 n \rceil + 4$ and set
\[
L := \lceil \log_2 (n/2) \rceil, \qquad w := d_1 - 1 - L \ge d_1/2.
\]
For $x \in \{0,1\}^{d_1}$ write $x = (\mathrm{cat}(x), \mathrm{idx}(x),
\mathrm{pat}(x))$ where $\mathrm{cat}(x) \in \{0,1\}$ is the first
bit, $\mathrm{idx}(x) \in \{0,1\}^L$ is the next $L$ bits (interpreted as an integer in $[n/2]$), and $\mathrm{pat}(x) \in \{0,1\}^w$ is the
remaining $w$ bits. Define

\[
\begin{aligned}
f_*(X) := \mathbf 1 \Big[ \exists\, x_A, x_B \in X :\  \mathrm{cat}(x_A) = 0,\ \mathrm{cat}(x_B) = 1,\ &\mathrm{idx}(x_A) = \mathrm{idx}(x_B), \\
& \mathrm{pat}(x_A) \wedge \mathrm{pat}(x_B) \ne 0 \Big]
\end{aligned}
\]
where $\wedge$ is coordinate-wise AND on $\{0,1\}^w$.

\begin{proposition}[SC$_2$ upper bound for $f_*$]
\label{prop:fstar-sc2}
For $\tol < 1/(2n^2)$, $f_* \in \SC_2^\tol$ with $O(d_1)$ parameters.
\end{proposition}
 
\begin{proof}
    At each support $\{i, j\}$ with $i \ne j$, we read $x_i$ and $x_j$ and check whether they satisfy the predicate witnessing $f_*$: $\mathrm{cat}(x_i) = 0$, $\mathrm{cat}(x_j) = 1$, $\mathrm{idx}(x_i) = \mathrm{idx}(x_j)$, and $\mathrm{pat}(x_i) \wedge \mathrm{pat}(x_j) \ne 0$. Each check is an $O(d_1)$-orbit Boolean computation at support $\{i, j\}$. Aggregating the indicator over all $i \ne j$ at support $\emptyset$ and thresholding via single-bit $\rho$ gives $f_*$ in $O(d_1)$ parameters.
\end{proof}
 
\begin{proposition}[SC$_1$ lower bound for $f_*$]
\label{prop:fstar-sc1}
Any $\SC_1^\tol$ circuit computing $f_*$ has parameter size
$\Omega(nd_1/\log(1/\tol))$, and hence $\Omega(nd_1/\log n)$ when $\tol\ge n^{-c}$.
\end{proposition}
 
\begin{proof}
As with $f_2$, we reduce a DISJ instance to $f_*$ and appeal to
the simulation lemma. Specifically, $f_*$ lets each
pair of input elements jointly examine a $w$-bit pattern,
so a single pair encodes $w \approx d_1/2$ DISJ coordinates rather
than one. This lets us reduce from $\DISJ_N$ with $N$ as large as
$(n/2) \cdot w \ge n d_1 / 4$, improving the bound by a factor of $d_1$.
 
Set $N := (n/2) \cdot w \ge n d_1 / 4$. Alice holds $u \in \{0,1\}^N$,
Bob holds $v \in \{0,1\}^N$, and they wish to decide $\DISJ_N(u,v)$.
 
\emph{Encoding DISJ.} Partition
$u$ into $n/2$ blocks $u_1, \ldots, u_{n/2}$ of $w$ bits each, and
similarly partition $v$ into $v_1, \ldots, v_{n/2}$. We will construct
a multiset $X(u,v)$ of $n$ elements so that:
\begin{itemize}
    \item For each block index $i$, Alice contributes one element
    $\alpha_i$ encoding her block $u_i$;
    \item Bob contributes one element $\beta_i$ encoding his block $v_i$;
    \item $f_*$'s predicate fires on the pair $(\alpha_i, \beta_i)$
    iff blocks $u_i$ and $v_i$ share a 1-bit (i.e., some DISJ
    coordinate in block $i$ has $u = v = 1$).
\end{itemize}
That is, for each $i \in [n/2]$:
\begin{itemize}
    \item Alice contributes $\alpha_i := \bigl(0,\ \mathrm{bin}_L(i-1),\ u_i\bigr)$;
    \item Bob contributes $\beta_i := \bigl(1,\ \mathrm{bin}_L(i-1),\ v_i\bigr)$.
\end{itemize}
Let $X(u,v) = \{\alpha_i : i \in [n/2]\} \cup \{\beta_i : i \in [n/2]\}$,
a multiset of size $n$.
 
\emph{Correctness of the reduction.}  The predicate in $f_*$
requires a pair $(x_A, x_B) \in X \times X$ with
$\mathrm{cat}(x_A) = 0$, $\mathrm{cat}(x_B) = 1$. So $x_A \in
\{\alpha_i\}_i$ and $x_B \in \{\beta_j\}_j$. Matching indices forces
$\mathrm{bin}_L(i-1) = \mathrm{bin}_L(j-1)$, i.e., $i = j$. Then the
pattern fields are $u_i$ and $v_i$, whose bitwise AND is nonzero
iff $u_i, v_i$ share a 1-bit. Taking the disjunction over $i$:
\[
f_*(X(u,v)) = 1 \iff \exists i \in [n/2]\ \exists k \in [w] :\ u_{i,k} = v_{i,k} = 1 \iff \lnot \DISJ_N(u,v).
\]
 
As in the previous proof, Alice and
Bob simulate $C$ on $X(u,v)$ using the simulation lemma
(\Cref{lem:sc1-simulation}), exchanging $O(P \log(1/\tol))$ bits. The
output of $C$ equals $\lnot\DISJ_N(u,v)$. Since
$\DISJ_N$ requires $\Omega(N) = \Omega(nd_1)$ bits,
$O(P \log(1/\tol)) \ge \Omega(n d_1)$, giving $P = \Omega(n d_1 / \log(1/\tol))$.
\end{proof}

\begin{remark}[Tightness of canonicalization]
\label{rem:canon-tight}
Let $d_1\ge2\lceil\log_2n\rceil+4$ and $\tol\le1/2$. Suppose an $\SC_1^\tol$ circuit has support-$\emptyset$ values that determine the input multiset under every admissible noise realization, as does the output $S$ of \Cref{alg:multiset-extraction}. Then it requires $\Omega(nd_1/\log(1/\tol))$ aggregation orbits.

Indeed, let $A$ be the number of aggregation orbits. The protocol of \Cref{lem:sc1-simulation} charges only aggregations, so both parties learn these values with $O(A\log(1/\tol))$ bits. In the reduction of \Cref{prop:fstar-sc1}, they can then compute $f_*$ from the multiset and decide $\DISJ_N$, where $N=\Omega(nd_1)$. The communication lower bound gives the claim.
\end{remark}

\begin{proposition}[A neural network for $f_*$]
\label{prop:fstar-asym}
$f_*$ is computed by a neural network (\Cref{def:nn}) of size $O(nd_1\log^2n)$.
\end{proposition}
\begin{proof}
For each index, let $\alpha,\beta$ be the coordinatewise ORs of the patterns in categories $0,1$ respectively. A pair with that index witnesses $f_*$ iff $\alpha\wedge\beta\ne0$: any common $1$-bit comes from some element of each category.

Sort the inputs by $\mathrm{idx}$ using Batcher's network \cite{10.1145/1468075.1468121}. It uses $O(n\log^2n)$ comparators, each comparing $L$ bits and swapping $d_1$ bits in $O(d_1)$ exact gates (\Cref{rem:boolean}). Scan the sorted inputs, resetting $\alpha,\beta$ at each new index and updating the appropriate OR by category. Keep an output flag recording whether $\bigvee_k(\alpha_k\wedge\beta_k)$ has ever been $1$. The scan costs $O(d_1)$ gates per element, giving $O(nd_1\log^2n)$ gates overall, including the $nd_1$ input gates.
\end{proof}

\section{Experimental details}
\label{app:experiments}

\paragraph{Data.}
For collision counting (\Cref{fig:separation}), each example is a set of
$n = 64$ binary vectors of length $d_1 = 8$, drawn i.i.d.\ uniformly from
$\{-1, +1\}^{d_1}$; the label is
$y(X) = \log\bigl(1 + \#\{(i, j) : i < j,\; x_i = x_j\}\bigr)$, the
log-count of coincident pairs.
For the graph tasks (\Cref{fig:inclusion}), each example is a random
Erd\H{o}s--R\'enyi graph on $n = 20$ vertices with edge probability
$p = 0.4$, encoded as a symmetric matrix $W \in \mathbb{R}^{n \times n}$
with $W_{uv}$ drawn i.i.d.\ from $\mathrm{Uniform}[0, 1]$ on present edges
and $0$ on absent edges (so $d_2 = 1$). The Ising task additionally
includes a per-vertex label $\sigma_v \sim \mathrm{Bernoulli}(1/2)$
encoded as a single bit ($d_1 = 1$); the target is the bilinear pairing
$\sum_{u < v} W_{uv}\,\sigma_u \sigma_v$.\footnote{We use the $\{0, 1\}$
form of the Ising spins rather than $\{\pm 1\}$; the two
are affinely equivalent ($s_v = 2\sigma_v - 1$) and produce the same
$\SC_2$-classification of the target.} Note that the experiments use continuous edge weights, while our theorems are stated for boolean input; in practice the continuous values are quantized to FP32 floats, which contributes a constant factor to $d_2$ that is absorbed into the $\tilde O$ notation (\Cref{sec:prelims-input}).

Training data is generated online from the task distribution: a pool of
$50{,}000$ examples is regenerated every
$\lfloor 50{,}000 / 64 \rfloor = 781$ steps and minibatches are sampled
uniformly from the current pool. Validation uses a fresh sample of
$5{,}000$ (collision) or $2{,}000$ (graph tasks) examples drawn at the
start of training and held fixed across the run;
no separate test split is
used, since the online regime makes the validation sample i.i.d.\ to the
training distribution.
Outputs are normalized so $\mathrm{Var}(y) \approx 1$ on the graph tasks
(centering and scaling by population constants estimated from $10^5$
samples), and the collision target is left unnormalized at its empirical
variance $\approx 0.108$ at $(n, d_1) = (64, 8)$.

\paragraph{Architectures.}
All architectures use ReLU activations and PyTorch-default Linear
initialization. The hidden width $h$ is the only varied parameter; depth
and other structural choices are fixed per architecture. Across all
configurations, $P$ is varied by binary-searching over $h$ to hit each
target (six log-spaced points in $[2 \times 10^3,\,2 \times 10^5]$ for
collision; six in $[3 \times 10^3,\,2 \times 10^5]$ for the
average-edge-weight task; eight in $[3 \times 10^2,\,2 \times 10^5]$ for
variance; six in $[3 \times 10^2,\,2 \times 10^5]$ for Ising). Note that here $P$ refers to the PyTorch weight count, which differs from $\psize$ by a constant factor depending on the architecture, since a weighted sum of $r$ inputs uses $\Theta(r)$ gates (\Cref{def:nn}). The specification of the architectures is as follows.

\begin{itemize}
    \item \textit{Stacked DeepSet.}
Our DeepSet consists of three rounds of interactivity. Round
$k$ computes $h_v^{(k+1)} = \phi_k\bigl([\,h_v^{(k)},\,\sum_u h_u^{(k)}\,]\bigr)$
with $\phi_k$ a 2-layer MLP of width $h$. The model constructs a support $\emptyset$ sum-pool over elements, then returns the output of a 3-layer MLP of width $h$ to a scalar.

    \item \textit{Modified Set Transformer.}
We compute
$\sum_{i \neq j} \xi(x_i, x_j)$, with
$\xi(x_i, x_j) = \mathrm{MLP}\bigl([\,x_i,\, x_j,\, x_i \odot x_j\,]\bigr)$
a 2-layer MLP of width $h$ applied to the concatenation of the two
vectors and their elementwise product, followed by a 2-layer rho readout
of width $h$. This matches an $\xi_{ij} =
\mathrm{MLP}(x_i, x_j)$ replacement of the inner-product attention head at support $\{i, j\}$,
with the addition of $x_i \odot x_j$ as a third input feature. 

    \item \textit{GNN with edge features.}
A GIN-style network with $L = 3$ message-passing layers using edge
weights:
\[
  h_v^{(t+1)} = \mathrm{MLP}_t\!\Bigl(
    (1 + \varepsilon_t)\,h_v^{(t)}
    + \sum_{u \in N(v)} f_t(h_u^{(t)},\, w_{uv})
  \Bigr),
\]
where $\mathrm{MLP}_t$ and $f_t$ are 2-layer MLPs of width $h$ and
$\varepsilon_t \in \mathbb{R}$ is a learnable scalar (initialized to $0$).
The initial node embedding is a linear map of the constant $\mathbf{1}$
into width $h$. We return a sum-pool over vertices followed by a 2-layer
MLP of width $h$.

    \item \textit{GNN with node and edge features.}
Identical to the previous architecture except the initial embedding takes
the binary label $\sigma_v$ as input rather than $\mathbf{1}$.

\end{itemize}

\paragraph{Training.}
We train each cell with Adam at base learning rate $10^{-3}$ on a cosine
schedule decaying to $10\%$ of base, batch size $64$, MSE loss. Step budgets are $25{,}000$ for the Stacked DeepSet on collision and $50{,}000$
for the Modified Set Transformer on collision (the latter exhibits a
sharp loss drop near step $\sim\!22{,}500$ at intermediate $P$, and
$25{,}000$ steps misses the transition for some seeds); $25{,}000$ for
the average-edge-weight task; $15{,}000$ for variance and Ising. All seeds train to the fixed budget. Validation MSE is evaluated every
$\max(\lfloor \text{steps}/10 \rfloor,\, 500)$ steps, and we report the
\emph{best} validation MSE attained over the run to discount late-training
divergence, which we observed.

\paragraph{Seeds and aggregation.}

Each configuration is trained for several seeds. Curves show the median best validation MSE among converged seeds, with their min and max shaded. Four of $28$ GNN runs at the smallest- or largest-$P$ cells of \Cref{fig:inclusion} stayed near $\mathrm{MSE}\approx1$ and were excluded; the reported curves are conditional on convergence. These failures were reproducible under fixed seeding.

\paragraph{Hardware and compute.}
All training was carried out on a single NVIDIA H100 80GB GPU.
Per-cell wall-clock times range from $\sim\!30$ seconds (small $P$,
Ising at $15{,}000$ steps) to $\sim\!9$ minutes (largest $P$, Modified
Set Transformer on collision at $50{,}000$ steps). The full sweep across
all four tasks, including the rerun seeds for the divergent cells,
totals approximately $25$ GPU-hours.

\end{document}